\documentclass[10pt,twocolumn,letterpaper]{article}

\usepackage[pagenumbers]{cvpr}

\usepackage{cuted} 

\usepackage{currfile} 

\usepackage{caption}

\usepackage{booktabs}
\usepackage{colortbl}
\usepackage{array}
\usepackage{tikz}
\usepackage{tcolorbox}
\tcbuselibrary{breakable,skins}
\newtcolorbox{promptbox}[1][]{breakable, enhanced, colback=black!3, colframe=black!50, boxrule=0.4pt, arc=1.2pt,
  left=4pt, right=4pt, top=3pt, bottom=3pt, before skip=5pt, after skip=9pt,
  colbacktitle=black!50, coltitle=white, fonttitle=\scriptsize\sffamily\bfseries, toptitle=1.2pt, bottomtitle=1.2pt, title={#1},
  fontupper=\fontsize{7.6}{9.1}\selectfont,
  before upper={\setlength{\parskip}{2.6pt}\setlength{\parindent}{0pt}\frenchspacing\sloppy}}
\newcommand{\ptag}[1]{\hfill{\mdseries #1}}  \newcommand{\pmono}[1]{{\fontsize{6.7}{9.1}\ttfamily\spaceskip=\fontdimen2\font plus 0.6\fontdimen2\font minus 0.15\fontdimen2\font\relax #1}}
\newenvironment{promptcode}{\par\vspace{1pt}\begingroup\fontsize{6.5}{7.9}\selectfont\ttfamily\raggedright\hbadness=10000\setlength{\parskip}{1pt}}{\par\endgroup\vspace{1pt}}
\newcommand{\pcla}[1]{\par\hangindent=1.6em\hangafter=1 #1\par}
\newcommand{\pclb}[1]{\par\hangindent=2.6em\hangafter=1\hspace*{1em}#1\par}
\newcommand{\pq}[3]{\par\hangindent=1.5em\hangafter=1\makebox[1.5em][l]{\textbf{#1.}}#2\\*{\color{black!58}#3}\par}  \newcommand{\pfact}[2]{\par\hangindent=1.1em\hangafter=1\makebox[1.1em][l]{#1}#2\par}  \newcommand{\pitem}[1]{\par\hangindent=0.9em\hangafter=1\makebox[0.9em][l]{--}#1\par}  \newcommand{\pcont}[1]{\par{\leftskip=0.9em #1\par}}  \usetikzlibrary{positioning,fit,calc,arrows.meta,decorations.pathreplacing}
\usepackage{multirow}
\usepackage{pifont}

\usepackage{xspace}
\newcommand{\bench}{BrainTRACE v2\xspace}
\newcommand{\benchone}{BrainTRACE\xspace}
\newcommand{\harness}{BrainReader\xspace}
\newcommand{\modelicon}[1]{\raisebox{-0.16ex}{\includegraphics[height=0.95em]{#1}}\hspace{0.25em}}

\definecolor{HuatuoBadge}{HTML}{2F9E73}

\newcommand{\qwenicon}{\modelicon{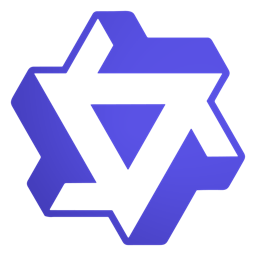}}
\newcommand{\internvlicon}{\modelicon{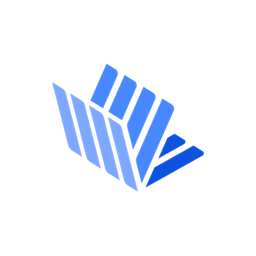}}
\newcommand{\gemmaicon}{\modelicon{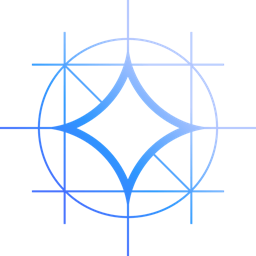}}
\newcommand{\lingshuicon}{\modelicon{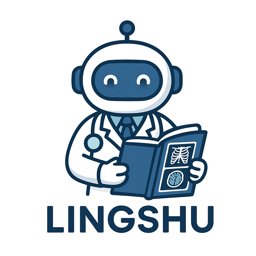}}
\newcommand{\huatuoicon}{\modelicon{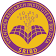}}
\newcommand{\mistralicon}{\modelicon{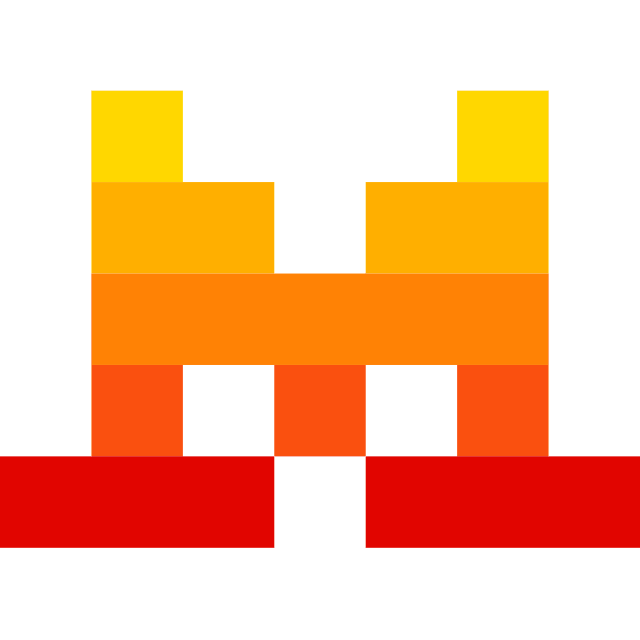}}
\newcommand{\glmicon}{\modelicon{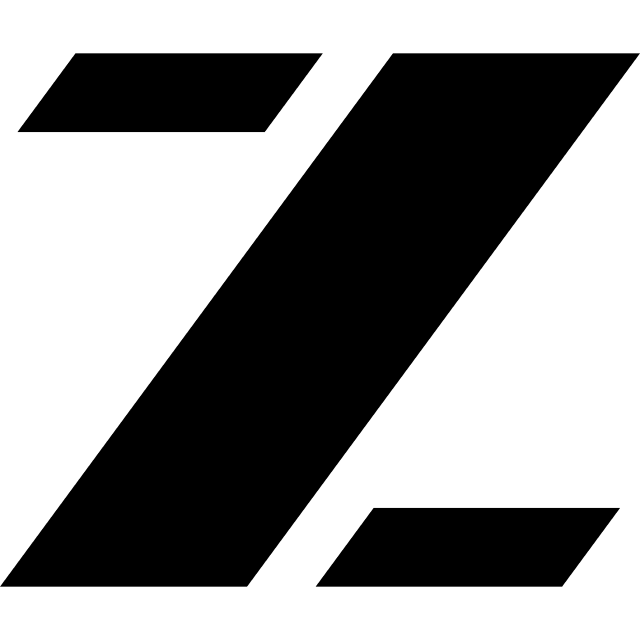}}
\newcommand{\metaicon}{\modelicon{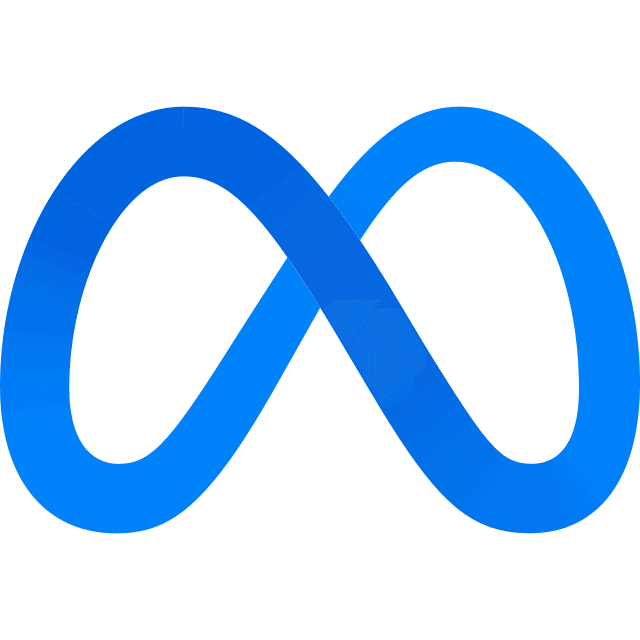}}
\newcommand{\anthropicicon}{\modelicon{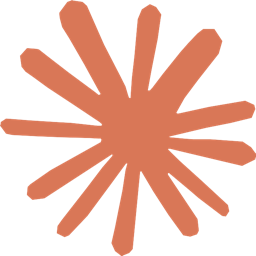}}
\newcommand{\openaiicon}{\modelicon{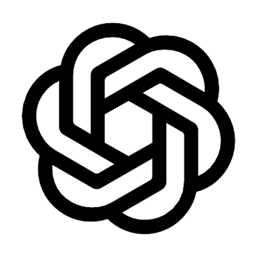}}
\newcommand{\geminiicon}{\modelicon{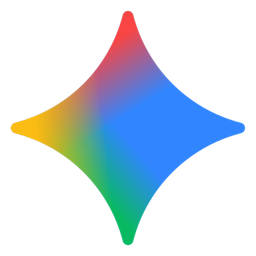}}
\newcommand{\deepseekicon}{\modelicon{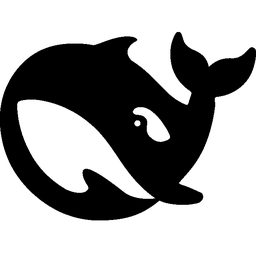}}

\definecolor{cvprblue}{rgb}{0.21,0.49,0.74}
\usepackage[pagebackref,breaklinks,colorlinks,allcolors=cvprblue]{hyperref}

\makeatletter
\newcommand{\tabinput}[2][t]{\begingroup
  \renewenvironment{table}[1][]{\@float{table}[#1]}{\end@float}\renewenvironment{table*}[1][]{\@dblfloat{table}[#1]}{\end@dblfloat}\input{#2}\endgroup}
\makeatother

\def\confName{CVPR}
\def\confYear{2027}

\title{BrainTRACE v2: Benchmarking Vision-Language Models and Tool-Using Agents on Multi-Disease, Longitudinal Brain MRI}

\author{
Qizhen Lan$^{1}$ \quad Hang Zhang$^{2}$ \quad Xiangchen Guan$^{3}$ \quad Jingwei Duan$^{4}$ \quad Yao Zhao$^{4}$\\
Mengchen Fan$^{5}$ \quad Ruiqi Chen$^{6}$ \quad Shuheng Cao$^{7}$ \quad Xi Xiao$^{5}$ \quad Liang He$^{8}$\\
Yanshan Wang$^{2}$ \quad Xiaoqian Jiang$^{1}$\\[0.4em]
{\normalsize $^{1}$UTHealth Houston \quad $^{2}$University of Pittsburgh \quad $^{3}$Amazon}\\
{\normalsize $^{4}$The University of Texas MD Anderson Cancer Center \quad $^{5}$University of Alabama at Birmingham}\\
{\normalsize $^{6}$University of Michigan \quad $^{7}$University of California, San Diego \quad $^{8}$ETH Zurich}\\[0.5em]
{\normalsize \href{https://lanqz7766.github.io/BrainTRACE-v2/}{\texttt{lanqz7766.github.io/BrainTRACE-v2}}}
}

\begin{document}
\maketitle
\begin{abstract}
Radiologists read brain MRIs through a sequence of visual judgments across patient visits and synthesize their findings into a written report. However, existing vision-language model (VLM) benchmarks only ask isolated questions on preselected 2D slices, while medical agent benchmarks restrict brain tasks to tumor cohorts and omit written reports. To bridge these gaps, we introduce \textbf{BrainTRACE v2}, the first benchmark to evaluate clinical brain MRI reading from initial triage to fact-scored longitudinal reports. Co-designed with physicians across 18 datasets, BrainTRACE v2 unites routine clinical scans, including normal studies, with annotated disease cohorts across 10,262 single-step questions and 35 multi-visit complete readings. Alongside the benchmark, we propose \textbf{BrainReader}, a radiology agentic harness with 18 specialist tools and 25 clinical reading skills. Evaluating the same frontier models on the same patients across 2D slices, a base 3D coding agent, and BrainReader reveals a clear capability gap. Frontier VLMs on 2D slices fail on over half of longitudinal reports. Crucially, granting 3D volumes and Python in a base agent brings no significant first-reading gain for four of five frontier models, proving that raw 3D access and general coding are not enough. Equipped with BrainReader, all five models jump by 21 to 26 points in first-reading accuracy, enabling open-weight models to decisively outperform closed-source frontier VLMs. We will release the benchmark, evaluation suite, and BrainReader.

\end{abstract}

\section{Introduction}
\label{sec:intro}

\begin{figure*}[t]
\centering
\includegraphics[width=\textwidth]{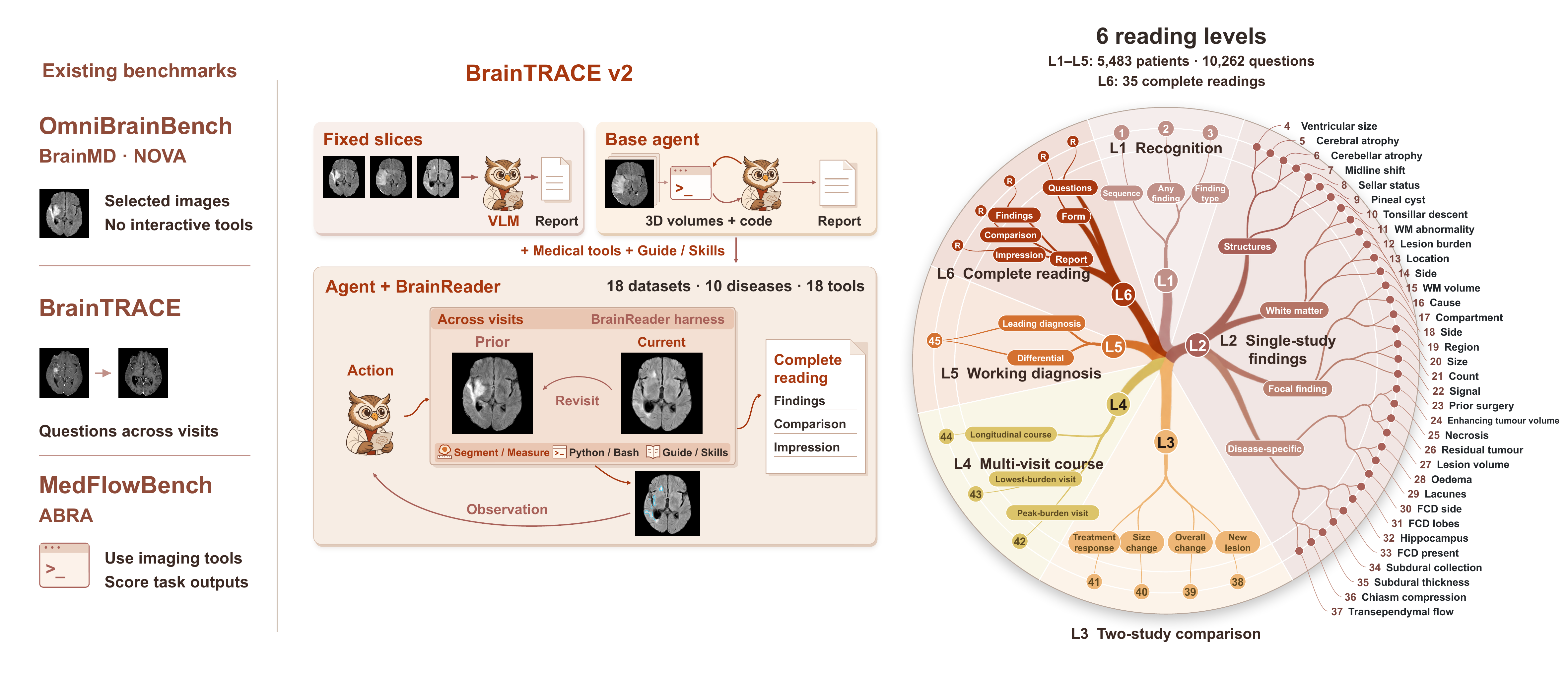}
\caption{Overview of \bench. Existing brain MRI benchmarks score isolated tasks on preselected 2D slices, while medical agent benchmarks restrict brain tasks to oncology cohorts without evaluating written reports. \bench unites a routine clinical population (including normal studies) with public disease cohorts to follow the complete clinical workflow from initial triage to a fact-scored longitudinal report, evaluating identical models on fixed 2D slices, as a base 3D coding agent, and with \harness.}
\label{fig:route}
\end{figure*}

Reading a clinical brain MRI requires far more than answering isolated questions on a single image. Radiologists inspect 3D volumes across multiple pulse sequences~\cite{ellingson2015consensus}, triage normal from abnormal scans, and track subtle changes across serial visits to write an actionable clinical report. In post-treatment glioma surveillance, clinical decisions depend on whether the enhancing tumor has grown~\cite{wen2010rano,wen2023rano2}, requiring precise 3D measurement on the current scan~\cite{kickingereder2019automated}, direct comparison against prior visits, and a clear synthesis in the final report~\cite{weinberg2018management}.

Existing benchmarks fail to capture this clinical reality. Standard brain MRI benchmarks~\cite{peng2025omnibrainbench,bercea2025novabenchmarkanomalylocalization,wang2024brainmd,lei2024radgenomebrain} test vision-language models (VLMs) on isolated questions over preselected 2D slices drawn mostly from lesion cohorts. Recent medical agent benchmarks~\cite{shen2026medflowbench,abra2026,erdur2026agentic} introduce 3D volumes and external tools (\cref{fig:route,tab:related}), yet their brain tasks are confined to tumor cohorts and none evaluates a written radiology report. Together, prior work leaves three critical blind spots. First, excluding normal studies bypasses clinical triage, hiding whether models over-call disease on routine scans. Second, scoring isolated questions or single-visit outputs cannot test whether accurate individual steps synthesize into a coherent longitudinal report across visits. Third, no benchmark compares static 2D VLMs and interactive 3D agents on the same patients through to a scored clinical report.

\definecolor{rqback}{HTML}{FBF1E7}\definecolor{rqframe}{HTML}{A83810}\begin{tcolorbox}[colback=rqback,colframe=rqframe,boxrule=0.5pt,arc=1mm,left=1.5mm,right=1.5mm,top=1mm,bottom=1mm]
\textbf{Research questions.} (\textbf{RQ1}) When a patient returns for a follow-up brain MRI, can a frontier VLM viewing fixed 2D slices across visits turn single-step perception into an accurate longitudinal report? (\textbf{RQ2}) When the same model is equipped first with 3D volumes and code execution as a base agent, and then with a specialist radiology harness, how much does each capability improve reading accuracy and report quality?
\end{tcolorbox}

We answer both questions with \textbf{\bench}, the first benchmark to evaluate clinical brain MRI reading along the complete diagnostic route from normality triage to a fact-scored longitudinal report. \bench unites the routine clinical population MR-RATE~\cite{mrrate2026}, where roughly one-third of studies have no intracranial finding, with 17 public cohorts whose voxel segmentations, volumetric measurements, and clinical ratings provide quantitative references absent from routine reports. Across these 18 datasets, tasks span single-step questions (with dedicated references for ten diseases) and complete multi-visit readings. To avoid cueing the diagnosis, a model locks the full report (the \emph{first reading}) before any question appears and commits to a working diagnosis before it sees disease-specific questions. Every reference answer and report fact is grounded in a verbatim clinical statement or cohort annotation and verified through multi-round physician audits.

To evaluate identical models on the same patients under a controlled protocol, we compare five frontier models across three progressive settings: as a VLM on 2D slices (\emph{fixed slices}), as a \emph{base agent} given 3D volumes, a shell, Python, and an image viewer, and with \textbf{\harness}, our model-agnostic agentic harness for 3D neuroimaging. \harness pairs 18 tools, including volume viewing, cross-visit alignment, and 3D lesion segmentation and measurement, with a one-page guide of 25 reading skills distilled from clinical reading guidance such as RANO~\cite{wen2010rano,wen2023rano2}.

Our contributions are:
\begin{itemize}[leftmargin=*,itemsep=1pt,topsep=2pt]
\item \textbf{Benchmark from triage to report.} \bench spans 18 datasets with 10{,}262 single-step questions built with physicians and 35 multi-visit complete readings that end in a fact-scored report (\cref{sec:task}).
\item \textbf{\harness, our harness for brain MRI reading.} It is model-agnostic and gives an agent 18 radiology tools and a one-page guide of 25 reading skills (\cref{sec:conditions}).
\item \textbf{3D volumes and code alone are not enough.} The same five models read the same 35 patients on fixed slices, as a base agent, and with \harness. 3D volumes and code bring no significant first-reading gain for four of the five models, while \harness raises all five by 21 to 26 points. With \harness, the two open-weight models (76.0\% and 80.5\%) exceed the three closed-source models on fixed slices (55.1--60.6\%) (\cref{sec:readings}).
\end{itemize}

\section{Related Work}
\label{sec:related}

\providecommand{\yesmark}{\textcolor{MarkYes}{\ding{51}}}
\providecommand{\partmark}{\textcolor{MarkYes!62}{(\ding{51})}}
\providecommand{\nomark}{\textcolor{black!30}{\ding{55}}}
\providecommand{\namark}{\textcolor{black!35}{--}}
\definecolor{MarkYes}{HTML}{A83810}
\definecolor{BenchRow}{HTML}{FBEBD9}
\newsavebox{\relatedbox}
\begin{table*}[t]
\centering
\footnotesize
\setlength{\tabcolsep}{3.5pt}
\renewcommand{\arraystretch}{1.12}
\caption{Brain MRI and agentic medical imaging benchmarks compared with \bench.}
\label{tab:related}
\sbox{\relatedbox}{\begin{tabular}{ll r r@{\hspace{3pt}}l ccccc l}
\toprule
 & & & & & \multicolumn{2}{c}{Data} & \multicolumn{3}{c}{Evaluation} & \\
\cmidrule(lr){6-7}\cmidrule(lr){8-10}
Benchmark & Organ & Datasets & \multicolumn{2}{l}{Scale} & Routine & Multi-visit & Report & Agent & No-tool & Reference \\
\midrule
\rowcolor{black!5}\multicolumn{11}{l}{\emph{Single-pass brain MRI benchmarks}} \\
BrainMD~\cite{wang2024brainmd} & brain tumor & 1 & 2{,}453 & studies & \nomark & \partmark & \nomark & \nomark & \namark & report-derived labels \\
OmniBrainBench~\cite{peng2025omnibrainbench} & brain, multimodal & 30 & 9{,}527 & q & \nomark & \nomark & \partmark & \nomark & \namark & metadata, reports \\
AutoRG-Brain~\cite{lei2024radgenomebrain} & brain & 5 & 3{,}408 & pairs & \nomark & \nomark & \yesmark & \nomark & \namark & reports, masks \\
NOVA~\cite{bercea2025novabenchmarkanomalylocalization} & brain & 1 & 906 & scans & \nomark & \nomark & \partmark & \nomark & \namark & boxes, captions \\
\benchone~\cite{braintrace2026} & brain & 1 & 7{,}273 & q & \yesmark & \yesmark & \partmark & \nomark & \namark & reports, measurements \\
\addlinespace[2pt]
\rowcolor{black!5}\multicolumn{11}{l}{\emph{Agents with tools}} \\
MedFlowBench~\cite{shen2026medflowbench} & brain, lung, breast & 5 & 1{,}459 & cases & \nomark & \partmark & \nomark & \yesmark & \partmark & hidden masks, labels \\
ABRA~\cite{abra2026} & lung, breast & 3 & 655 & tasks & \nomark & \partmark & \nomark & \yesmark & \nomark & template trajectories \\
Erdur~\etal~\cite{erdur2026agentic} & brain tumor & 10 & 1{,}608 & queries & \nomark & \yesmark & \partmark & \yesmark & \nomark & LLM judge \\
\midrule
\rowcolor{BenchRow}\textbf{\bench} & brain & \textbf{18} & \multicolumn{2}{l}{\textbf{10{,}262 q, 35 readings}} & \yesmark & \yesmark & \yesmark & \yesmark & \yesmark & reports, masks, ratings \\
\bottomrule
\end{tabular}}
\usebox{\relatedbox}\par\smallskip
\parbox{\wd\relatedbox}{\scriptsize \partmark{}: in part. \emph{Routine}: clinical population with normal studies. \emph{Report}: a free-text report is scored (in part: only open-ended answers or captions). \emph{No-tool}: same items also run without tools.}
\end{table*}

\paragraph{Medical VQA and brain MRI benchmarks.}
Medical vision-language models~\cite{li2023llavamed,moor2023medflamingo,wu2025radfm,ge2025deciphermr} and benchmarks have expanded from 2D images~\cite{lau2018vqarad,liu2021slake,he2020pathvqa,hu2024omnimedvqa,chen2024gmaimmbench} to 3D volumes~\cite{bai2024m3d,hamamci2024ctrate}, longitudinal pairs~\cite{bannur2023learning,hu2023medicaldiffvqa,tang20253drad}, structured reasoning~\cite{lee2026cxreasonbench} and report evaluation~\cite{jain2021radgraph,yu2023progress,yu2023rexval,ostmeier2024green,bannur2024maira2,huang2024fineradscore,bologna2026vert,zhang2024rexrank}. In brain MRI, benchmarks test slice selection~\cite{wang2024brainmd}, multi-stage 2D tasks~\cite{peng2025omnibrainbench}, rare-pathology localization~\cite{bercea2025novabenchmarkanomalylocalization}, single-visit grounded reporting~\cite{lei2024radgenomebrain}, 2D tumor or neurological classification~\cite{guo2026mmneuroonco,trojachanec2026neurovlmbench} and multi-slice spatial grounding~\cite{moukheiber2026beyond}. On longitudinal MR-RATE patients, \benchone~\cite{braintrace2026} built report-grounded questions where the best VLM reached 41.9\% closed-form accuracy on fixed slices. All of these benchmarks evaluate models in a single pass on fixed inputs without interactive tools. \bench extends \benchone with single-study patients, disease-specific questions from public datasets, complete readings that end in a fact-scored report, and agentic evaluation with \harness.

\paragraph{Medical agents and tool-use benchmarks.}
Beyond general visual-programming, coding and computer-use agents~\cite{suris2023vipergpt,jimenez2024swebench,xie2024osworld}, medical agents address simulated consultations~\cite{schmidgall2026agentclinic,fan2025aihospital}, multi-agent decision-making~\cite{kim2024mdagents}, electronic health records~\cite{jiang2025medagentbench}, biomedical data science~\cite{xu2026medagentgym} and tumor boards~\cite{vasilev2025mtbbench}. Dedicated imaging agents call specialist tools across modalities~\cite{li2024mmedagent,nath2025vilam3} or for chest X-rays~\cite{fallahpour2025medrax}, generate code to segment brain structures~\cite{hoopes2024voxelprompt} and read rare brain MRI with viewer tools and literature retrieval~\cite{alim2026gaze}. Recent radiology work also benchmarks LLMs across tool suites~\cite{zheng2026radabench} and trains tool-integrated reasoning via reinforcement learning~\cite{lu2026medvistagym}. Closest to \bench, three benchmarks evaluate interactive viewer and processing tools (\cref{tab:related}): MedFlowBench checks slices and points against hidden masks in 3D Slicer~\cite{shen2026medflowbench}, ABRA scores trajectories across 21 function-calling tools on lung and breast studies~\cite{abra2026}, and Erdur~\etal compare three agent architectures on public brain tumor datasets~\cite{erdur2026agentic}. However, ABRA includes no brain studies~\cite{abra2026}, and the brain tasks of the other two stop at tumor subtyping and response~\cite{shen2026medflowbench} or LLM-judged tumor measurements and response~\cite{erdur2026agentic}, with no scored radiology report. Although MedFlowBench found that adding segmentation moved scores in both directions~\cite{shen2026medflowbench}, none of the three covers a routine clinical population. \bench pairs single-step questions over MR-RATE and 17 public datasets with complete readings of identical patients across fixed slices, a base agent and the base agent with \harness.

\section{\bench Design and Construction}
\label{sec:task}
\label{sec:construction}

\begin{figure*}[t]
\centering
\includegraphics[width=\textwidth]{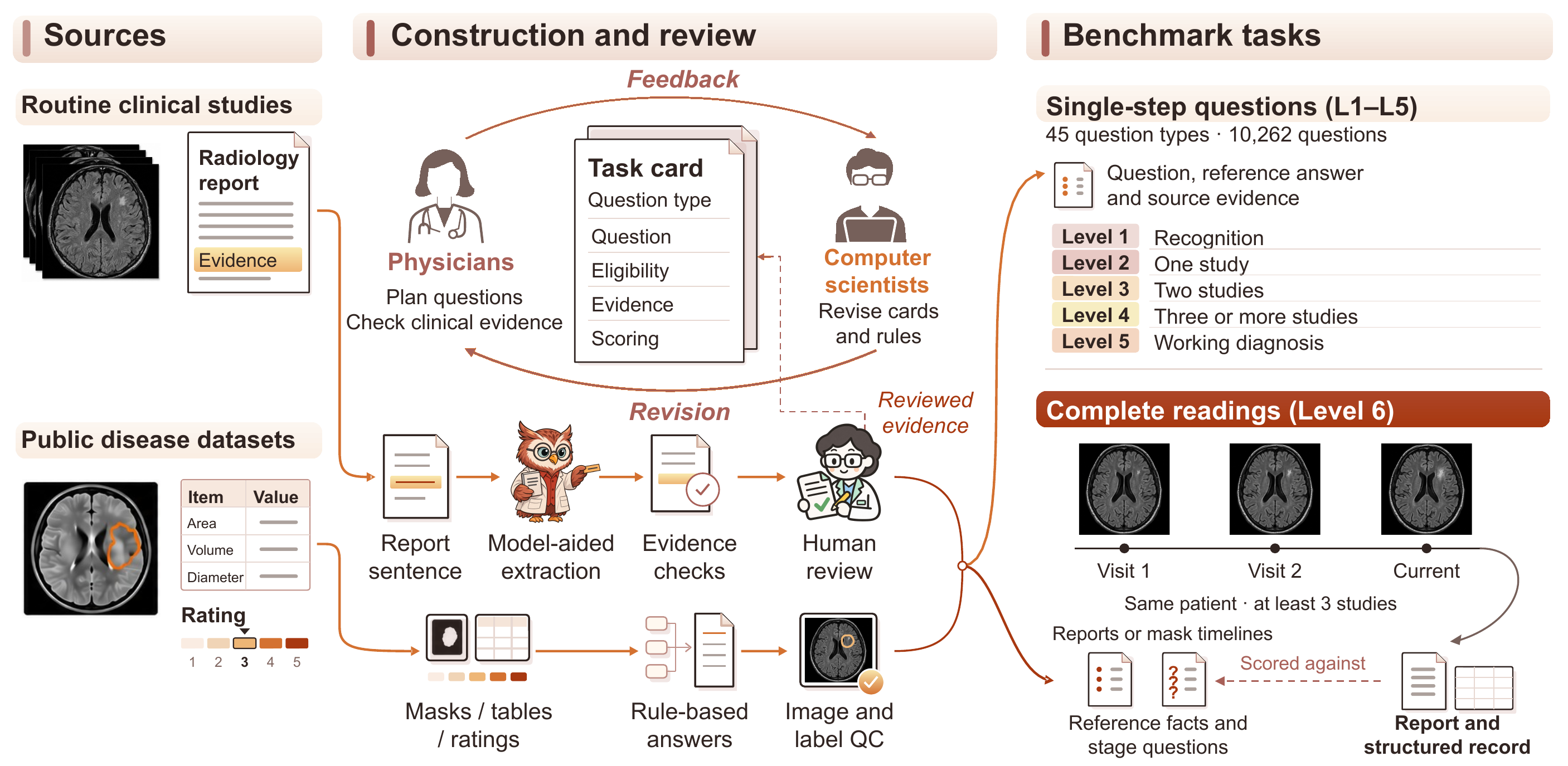}
\caption{How \bench is built. Every question starts from evidence in the sources: a sentence of a radiology report or a mask, measurement or rating of a public dataset (left). Task cards and extracted references are revised and reviewed with physicians over repeated rounds (middle). The questions are placed on six levels, from single steps to a complete reading whose report is scored against reference facts (right).}
\label{fig:pipeline}
\end{figure*}

\bench evaluates brain MRI reading through single-step questions and complete readings (\cref{fig:pipeline}).
In each task, a model receives one or more MRI studies (single-visit examinations) of one patient to answer a single-step question or, across visits, to write a radiology report with a structured record.

\subsection{Sources and reference answers}
\label{sec:cards}
\label{sec:sources}

\bench combines a routine clinical population with 17 public datasets because each supplies what the other lacks (\cref{tab:sources} and Appendix~B).
MR-RATE~\cite{mrrate2026} provides 98{,}334 routine brain MRI studies from 83{,}425 patients, each paired with a radiology report: about a third of its reports describe no intracranial finding and supply radiologist-confirmed normal studies, while 14{,}909 pairs of adjacent studies of the same patient include report comparisons for longitudinal questions.
The 17 public datasets add voxel segmentations, measurement tables and clinical ratings that routine reports do not hold.

\begin{table}[t]
\centering
\footnotesize
\setlength{\tabcolsep}{4pt}
\caption{Sources of \bench: the routine population and the public datasets by disease. The number of datasets is in parentheses and \emph{Patients} is the number of patients in each source.}
\label{tab:sources}
\begin{tabular}{@{}>{\raggedright\arraybackslash\hangindent=0.8em\hangafter=1}p{0.86\columnwidth}@{\extracolsep{\fill}}r@{}}
\toprule
Source (datasets) & Patients \\
\midrule
Routine population {\color{black!55}(1)}\enspace{\scriptsize\color{black!65}MR-RATE~\cite{mrrate2026}} & 83{,}425 \\
\midrule
Glioma {\color{black!55}(5)}\enspace{\scriptsize\color{black!65}MU-Glioma-Post~\cite{mahmoud2025mugliomapost}, LUMIERE~\cite{suter2022lumiere}, RHUH-GBM~\cite{cepeda2023rhuhgbm}, UCSF-PDGM~\cite{calabrese2022ucsfpdgm}, UPENN-GBM~\cite{bakas2022upenngbm}} & 1{,}459 \\
Metastasis {\color{black!55}(2)}\enspace{\scriptsize\color{black!65}UCSD-BMETS-Longitudinal~\cite{correiadeverdier2026ucsdbmets}, Pretreat-MetsToBrain~\cite{ramakrishnan2024pretreatmets}} & 500 \\
Demyelination {\color{black!55}(2)}\enspace{\scriptsize\color{black!65}MSLesSeg~\cite{guarnera2025mslesseg}, 3D-MR-MS~\cite{lesjak20183dmrms}} & 105 \\
Vestibular schwannoma {\color{black!55}(1)}\enspace{\scriptsize\color{black!65}UCSD-VS-Longitudinal~\cite{nguyen2026ucsdvs}} & 191 \\
Infarct {\color{black!55}(3)}\enspace{\scriptsize\color{black!65}SOOP~\cite{absher2024soop}, ISLES 2022~\cite{hernandezpetzsche2022isles}, ARC~\cite{gibson2024arc}} & 2{,}195 \\
Small vessel disease {\color{black!55}(2)}\enspace{\scriptsize\color{black!65}WMH 2017~\cite{kuijf2019wmh}, VALDO 2021~\cite{sudre2024valdo}} & 242 \\
Cortical dysplasia {\color{black!55}(1)}\enspace{\scriptsize\color{black!65}Bonn FCD II~\cite{schuch2023bonnfcd}} & 170 \\
Quality, calibration {\color{black!55}(1)}\enspace{\scriptsize\color{black!65}MR-ART~\cite{narai2022mrart}} & 148 \\
\bottomrule
\end{tabular}
\end{table}

\label{sec:goals}
\label{sec:inputs}
Across all sources, \bench separates what the model observes from the hidden reference that defines clinical correctness (Appendices~A and~B).
Each question type is defined by a \emph{task card} that fixes the wording, the answer options, which studies a question applies to, and how its reference is derived and scored.
Models receive the images, the question and the patient's age and sex, and complete readings add the referrer's reason for the examination when the source has it. Reports, masks, measurement tables, dates and any software that produced a reference remain hidden, apart from earlier-visit reports in complete readings (\cref{sec:harness}).

\label{sec:extraction}
\label{sec:maskref}
Every reference starts from source evidence (\cref{fig:pipeline}).
On MR-RATE, each reference traces to a verbatim sentence in the radiology report, with unstated inferences and contradictory reports excluded (Appendix~B).
An open-weight language model extracts the answer and its supporting sentence, automatic checks confirm that the sentence appears verbatim in the report and supports the answer, and on eight cards every kept item passes a further check.
On the 17 public datasets, each reference is computed from the dataset's masks and tables.
All datasets are split by patient before any card is written, into a small example split for developing the cards and a test split for scoring. Physicians worked with computer scientists over repeated rounds to plan the task cards and check reports, extracted answers, images and masks (\cref{fig:pipeline}).
Two physicians and one AI research scientist then reviewed retained test items by hand.

\subsection{Reading route and six levels}
\label{sec:route}

\begin{figure*}[t]
\centering
\includegraphics[width=\textwidth]{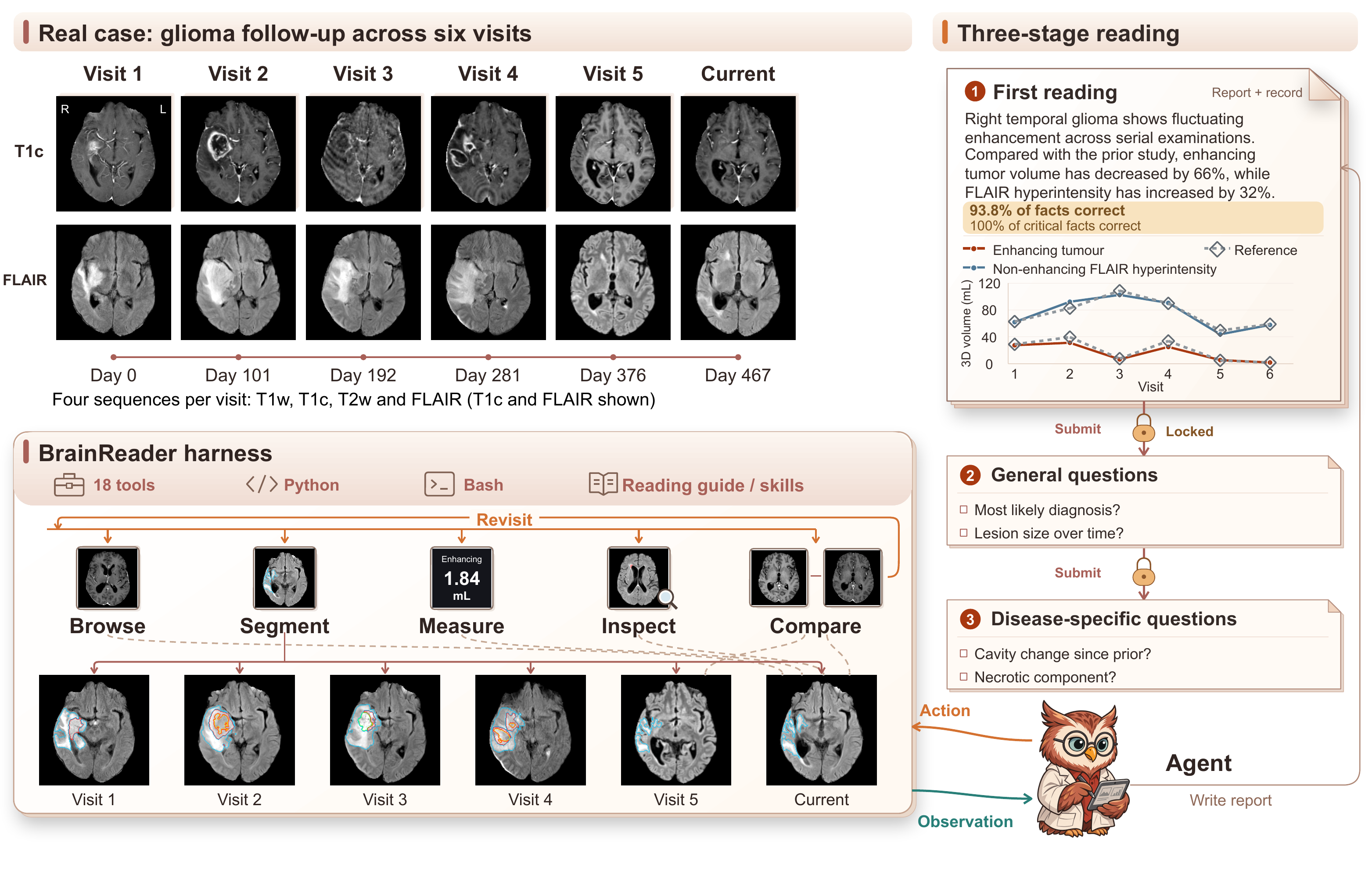}
\caption{\textbf{A complete reading with \harness on one patient.} Top left: six follow-up studies of a glioma patient over 467 days, with two of the four sequences shown~\cite{mahmoud2025mugliomapost}. Bottom left: the agent browses, segments, measures, inspects, compares and revisits the visits (tool outputs redrawn for display). Right: the three stages, each locked on submission. The first reading holds the report, which states 30 of 32 reference facts and all five critical facts correctly, with an illustrative plot of measured and reference volumes.}
\label{fig:reading}
\end{figure*}

\bench orders tasks along a radiologist's reading sequence across six levels, L1 through L6, so that every study is read from initial perception toward diagnosis without disclosing the disease in advance (\cref{fig:pipeline}).
\textbf{L1 (recognition)} covers MRI sequence identification, whether any intracranial finding is present, and the main finding type.
\textbf{L2 (single-study findings)} surveys anatomical structures, white matter changes, focal findings and single-study disease-specific questions within one examination (normal studies included).
\textbf{L3 (two-study comparison)} tests interval change, new lesions and treatment response between two studies of the same patient.
\textbf{L4 (multi-visit course)} tracks trajectories across three or more studies, such as the study with the largest or smallest tumor and the overall course.
\textbf{L5 (working diagnosis)} asks for the principal diagnosis from the imaging findings.
\textbf{L6 (complete reading)} requires reading all visits of a patient and writing a longitudinal radiology report (\cref{sec:harness}).
This six-level hierarchy localizes where a reading fails: errors can stem from missed findings, single-study misreading, misjudged change across studies (L3 and L4), wrong diagnoses, or failing to compose accurate steps into a report.

Ten diseases (glioma, metastasis, vestibular schwannoma, pituitary adenoma, infarct, hemorrhage, demyelination, small vessel disease, cortical dysplasia and hydrocephalus) carry dedicated references for disease-specific questions, whereas other routine conditions are evaluated through general findings and the working diagnosis.
In total, the test set contains 10{,}262 single-step questions (L1 to L5) from 5{,}483 patients across 45 question types (\cref{tab:fixed} and Appendix~A), together with 35 complete readings (L6) across 166 MRI studies.

\subsection{Complete readings and \harness}
\label{sec:harness}
\label{sec:conditions} 

In a complete reading (L6), a model receives all MRI studies of one patient across visits (\cref{fig:reading}) and works through three locked stages so that later questions cannot cue the report or the working diagnosis.
In the \emph{first reading} stage, before any question appears, the model inspects all visits and locks a free-text radiology report (Findings, Comparison and Impression) together with a structured record of study normality, major findings, interval changes and a working diagnosis with differentials.
Only after this submission is locked does the \emph{general questions} stage ask single-study and longitudinal questions and commit the model to a working diagnosis.
Once these answers are locked, the third stage presents \emph{disease-specific questions} so that specialist prompts cannot give away the diagnosis.
These questions still run when the working diagnosis is wrong, and the diagnosis and the disease-specific questions are scored separately.
Structured answers from all three stages are grouped into L1 through L5, and earlier-visit reports are available in every setting when present in the source (Appendix~C).

\paragraph{\harness.}
Our \harness equips a 3D volume-reading agent with 18 tools and a one-page reading guide (Appendix~F).
Fifteen medical tools view 3D volumes and jump to named structures, read intensities and series metadata, align studies across visits, and segment, measure and track lesions.
Three workflow tools request further MRI series, read an earlier visit's report and submit a stage.
The one-page guide distills 25 reading skills from clinical reading guidance such as RANO~\cite{wen2010rano,wen2023rano2} and specifies the search order, sequence reading rules, 3D measurement conventions and longitudinal change thresholds.

\paragraph{Three settings.}
\label{sec:settings}
In all three settings, each model starts from the same sequences of the same studies (Appendix~C).
In \emph{fixed slices}, matching the interface of \benchone~\cite{braintrace2026}, the model views up to 16 fixed axial levels of each study with T1, T2 and FLAIR side by side and has no tools. It answers each single-step question in one call and receives the slices of every study in a complete reading.
In the \emph{base agent}, the model receives the 3D volumes of the same sequences with a shell, Python and an image viewer that renders any slice or plane.
Because running code and viewing arbitrary planes already provide interactive volume access, the base agent serves as the control for 3D volume access and code execution.
In the \emph{base agent with \harness}, the base agent also receives the 18 tools and the reading guide of \harness.

\section{Experiments}
\label{sec:experiments}

\subsection{Experimental setup}
\label{sec:setup}

We evaluate 18 vision-language models on all 10{,}262 single-step questions from L1 to L5 on fixed slices (\cref{sec:route,tab:fixed}).
Eleven are open-weight general models, three are open-weight medical models and four are closed-source models.
Each model answers every single-step item once.
On the 35 complete readings at L6, five models run the three stages across all three settings (\cref{sec:harness,sec:settings}).
Execution details and additional fixed-slice runs appear in Appendices~C and~E.

\subsection{Evaluation metrics}
\label{sec:scoring}

\paragraph{Structured answers.}
Single-step questions and the 606 structured answers in complete readings are scored by exact match against the reference (Appendix~C).
The test-fitted \emph{majority baseline} selects the most common reference per task card and reaches 42.1\% accuracy and 37.2\% balanced accuracy.

\paragraph{Report scoring.}
Reports in complete readings are scored against 501 reference facts, of which 175 are \emph{critical facts} on study normality, main finding, diagnosis, side, and change or new lesions (Appendix~C).
A report \emph{passes} under the Qwen3.5-397B judge when every critical fact is stated correctly with no severe error from a contradiction.

\begin{figure}[t]
\centering
\includegraphics[width=\columnwidth]{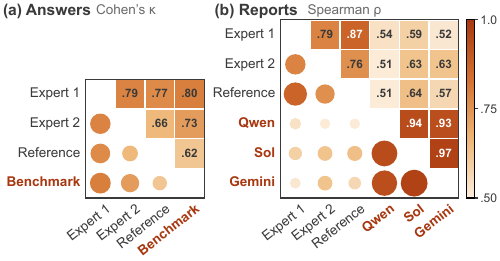}
\caption{\textbf{Agreement between experts, benchmark scoring and judges.} (a) Cohen's $\kappa$ on 60 structured answers. (b) Spearman $\rho$ on 20 reports. Squares print each coefficient and circles show it by size. Experts agree with benchmark scoring as closely as with each other, and the three judges agree at 0.93 or above. \emph{Reference} is a non-clinical rater, and automatic scorers are in bold.}
\label{fig:agreement}
\end{figure}

\paragraph{Judge and expert agreement.}
GPT-6.1 Sol and Gemini 3.8 Flash also scored the reports in \cref{tab:longmodels}, and all three judges gave the same label on 92.4\% of critical facts (Fleiss $\kappa=0.83$).
Two clinical experts certified by the American Board of Radiology and a reference rater checked 60 answers and 20 reports, blinded to model and setting (\cref{fig:agreement} and Appendix~E).
On answers, the experts agreed with benchmark scoring as closely as with each other.

\subsection{From single steps to reports (RQ1)}
\label{sec:results}

\renewcommand{\dblfloatpagefraction}{0.7}
\begin{table*}[p]
\definecolor{OverallTint}{HTML}{FBEBD9}
\centering
\footnotesize
\setlength{\tabcolsep}{2.4pt}
\renewcommand{\arraystretch}{1.05}
\caption{Fixed-slice accuracy (\%) on the test split by level and question group. \emph{Random choice} is the expected accuracy of choosing one listed option at random, \emph{cannot determine} included. \emph{Majority baseline} gives, for every task card, the answer that is most common among its references. Neither looks at the images. \emph{Bal.} is balanced accuracy: per-class accuracy averaged within a card and then over the 45 cards. Gray: at or below the majority baseline. Bold: best in each column.}
\label{tab:fixed}
\begin{tabular}{@{}l ccc cccc cccc ccc c >{\columncolor{OverallTint}}c>{\columncolor{OverallTint}}c@{}}
\toprule
 & \multicolumn{3}{c}{\textbf{L1 recognition}} & \multicolumn{4}{c}{\textbf{L2 single study}} & \multicolumn{4}{c}{\textbf{L3 comparison}} & \multicolumn{3}{c}{\textbf{L4 course}} & \textbf{L5} & \multicolumn{2}{c}{\textbf{Overall}} \\
\cmidrule(lr){2-4}\cmidrule(lr){5-8}\cmidrule(lr){9-12}\cmidrule(lr){13-15}\cmidrule(lr){16-16}\cmidrule(lr){17-18}
Model & SEQ & ANY & TYP & STR & WM & FOC & DIS & NEW & CHG & SIZ & RSP & MAX & MIN & CRS & DX & Acc. & Bal. \\
\midrule
\emph{Random choice} & 20.0 & 33.3 & 9.1 & 31.3 & 23.2 & 24.8 & 27.9 & 33.3 & 20.0 & 25.0 & 20.0 & 21.9 & 22.2 & 9.1 & 3.4 & 23.8 & 25.5 \\
\emph{Majority baseline} & 25.1 & 50.0 & 10.0 & 48.7 & 33.5 & 43.2 & 51.0 & 55.3 & 52.5 & 44.3 & 50.0 & 40.2 & 37.8 & 24.7 & 20.8 & 42.1 & 37.2 \\
\rowcolor{black!6}\multicolumn{18}{@{}l}{\emph{Open-weight general VLMs}} \\
\gemmaicon Gemma 4 31B~\cite{gemmateam2026gemma4} & 88.1 & \textbf{76.3} & 26.7 & 66.0 & 46.0 & 55.8 & 64.7 & \textbf{61.6} & \textbf{62.4} & 51.0 & \textcolor{black!38}{41.3} & 56.0 & 60.2 & \textcolor{black!38}{22.9} & 51.6 & 58.0 & 54.4 \\
\deepseekicon DeepSeek V4.1 Flash~\cite{deepseekai2026deepseekv41flash} & 76.8 & 58.1 & 24.4 & 68.2 & 45.7 & 50.5 & 58.4 & 56.9 & \textcolor{black!38}{39.1} & \textcolor{black!38}{42.3} & 52.2 & 54.1 & \textcolor{black!38}{36.7} & \textcolor{black!38}{19.6} & 47.0 & 51.9 & 52.0 \\
\qwenicon Qwen3.5-397B~\cite{qwen2026qwen35} & 90.0 & 67.0 & 25.2 & 71.9 & 47.7 & 53.3 & \textcolor{black!38}{47.7} & \textcolor{black!38}{53.5} & \textcolor{black!38}{31.4} & \textcolor{black!38}{39.7} & \textcolor{black!38}{50.0} & 43.5 & 51.0 & \textcolor{black!38}{11.4} & 44.7 & 50.6 & 50.2 \\
\metaicon Muse Glimmer 30B~\cite{abtahizadeh2026muse} & 79.1 & 65.6 & 30.0 & 53.6 & 41.1 & 44.8 & \textcolor{black!38}{42.4} & 55.6 & \textcolor{black!38}{51.5} & 52.0 & \textcolor{black!38}{30.4} & 60.8 & 59.2 & 25.5 & 49.1 & 48.4 & 44.4 \\
\qwenicon Qwen3.8-27B~\cite{qwen2026qwen38} & 68.5 & 57.4 & 17.4 & 63.9 & 41.5 & 47.6 & \textcolor{black!38}{50.1} & \textcolor{black!38}{52.5} & \textcolor{black!38}{33.9} & \textcolor{black!38}{35.5} & \textcolor{black!38}{43.5} & 44.5 & 42.9 & \textcolor{black!38}{9.2} & 43.3 & 46.5 & 47.1 \\
\glmicon GLM-4.6V~\cite{hong2025glm45v} & 47.9 & 59.3 & 19.6 & 63.0 & 33.9 & 44.2 & \textcolor{black!38}{48.2} & \textcolor{black!38}{55.3} & \textcolor{black!38}{48.5} & \textcolor{black!38}{37.4} & \textcolor{black!38}{45.7} & \textcolor{black!38}{37.8} & 42.9 & \textcolor{black!38}{3.7} & 42.5 & 44.8 & 44.7 \\
\internvlicon InternVL3.5-38B~\cite{wang2025internvl35} & 54.0 & 64.8 & 18.1 & 66.6 & 39.3 & 46.0 & \textcolor{black!38}{47.5} & \textcolor{black!38}{49.6} & \textcolor{black!38}{29.2} & \textcolor{black!38}{34.5} & \textbf{60.9} & \textcolor{black!38}{40.2} & 40.8 & \textcolor{black!38}{11.8} & 32.7 & 44.3 & 46.4 \\
\mistralicon Mistral Small 3.2 24B~\cite{mistral2025small32} & 26.2 & 54.1 & 18.9 & 60.6 & 41.7 & \textcolor{black!38}{38.7} & \textcolor{black!38}{47.1} & \textcolor{black!38}{46.8} & 53.9 & \textcolor{black!38}{33.2} & \textcolor{black!38}{43.5} & \textcolor{black!38}{23.4} & 46.9 & \textcolor{black!38}{4.1} & 44.5 & 42.8 & 42.1 \\
\qwenicon Qwen3-VL-30B-A3B~\cite{bai2025qwen3vl} & 32.3 & 61.1 & 14.1 & 60.5 & 39.4 & \textcolor{black!38}{40.3} & \textcolor{black!38}{50.0} & \textcolor{black!38}{53.2} & \textcolor{black!38}{27.1} & \textcolor{black!38}{33.9} & \textcolor{black!38}{50.0} & \textcolor{black!38}{34.0} & \textcolor{black!38}{35.7} & \textcolor{black!38}{4.4} & 39.1 & \textcolor{black!38}{41.8} & 44.2 \\
\qwenicon Qwen2.5-VL-32B~\cite{bai2025qwen25vl} & 32.3 & 54.8 & 17.8 & 59.1 & 39.0 & \textcolor{black!38}{31.4} & \textcolor{black!38}{36.6} & \textcolor{black!38}{45.5} & 57.9 & \textcolor{black!38}{37.3} & \textcolor{black!38}{47.8} & \textcolor{black!38}{34.9} & 46.9 & \textcolor{black!38}{7.7} & 35.4 & \textcolor{black!38}{39.8} & 38.2 \\
\qwenicon Qwen3-VL-8B~\cite{bai2025qwen3vl} & \textcolor{black!38}{21.7} & 66.3 & 18.1 & 66.6 & \textcolor{black!38}{30.7} & \textcolor{black!38}{39.1} & \textcolor{black!38}{43.1} & \textcolor{black!38}{45.5} & \textcolor{black!38}{26.5} & \textcolor{black!38}{34.6} & \textcolor{black!38}{34.8} & \textcolor{black!38}{33.5} & \textcolor{black!38}{34.7} & \textcolor{black!38}{5.2} & 37.4 & \textcolor{black!38}{39.3} & 41.8 \\
\midrule
\rowcolor{black!6}\multicolumn{18}{@{}l}{\emph{Open-weight medical VLMs}} \\
\huatuoicon HuatuoGPT-3-27B~\cite{chen2026onepo} & 70.6 & 60.4 & 17.4 & 65.2 & 43.0 & 49.9 & 52.2 & \textcolor{black!38}{50.9} & \textcolor{black!38}{27.6} & \textcolor{black!38}{37.2} & \textcolor{black!38}{50.0} & 52.2 & 49.0 & \textcolor{black!38}{14.4} & 41.1 & 47.7 & 48.3 \\
\gemmaicon MedGemma 27B~\cite{sellergren2025medgemma} & 30.2 & 63.0 & 17.4 & 58.9 & 37.4 & \textcolor{black!38}{34.1} & \textcolor{black!38}{43.0} & \textcolor{black!38}{52.7} & \textcolor{black!38}{50.8} & \textcolor{black!38}{29.6} & \textcolor{black!38}{32.6} & \textcolor{black!38}{32.5} & 38.8 & \textcolor{black!38}{5.5} & 40.8 & \textcolor{black!38}{40.5} & 40.2 \\
\lingshuicon Lingshu 32B~\cite{xu2025lingshu} & 26.0 & 63.3 & 20.4 & 55.7 & 36.1 & \textcolor{black!38}{29.8} & \textcolor{black!38}{38.3} & \textcolor{black!38}{50.6} & \textcolor{black!38}{37.6} & \textcolor{black!38}{27.5} & 52.2 & \textcolor{black!38}{34.4} & 45.9 & \textcolor{black!38}{15.9} & 25.5 & \textcolor{black!38}{36.7} & 38.4 \\
\midrule
\rowcolor{black!6}\multicolumn{18}{@{}l}{\emph{Closed-source VLMs}} \\
\geminiicon Gemini 3.8 Flash~\cite{googledeepmind2026gemini38flash} & 91.3 & 71.1 & 42.6 & 68.2 & \textbf{54.0} & \textbf{59.7} & \textbf{68.2} & \textcolor{black!38}{52.7} & \textcolor{black!38}{51.5} & 52.8 & \textcolor{black!38}{26.1} & 73.7 & 75.5 & 41.7 & \textbf{64.1} & \textbf{61.6} & \textbf{60.7} \\
\anthropicicon Claude Opus 5.5~\cite{anthropic2026claudeopus55} & \textbf{98.1} & 52.6 & \textbf{45.6} & \textbf{72.3} & 49.4 & 56.9 & 65.5 & 57.4 & \textcolor{black!38}{51.5} & 55.6 & \textbf{60.9} & \textbf{81.3} & \textbf{81.6} & 44.3 & 60.9 & 61.1 & 60.3 \\
\openaiicon GPT-6.1 Sol~\cite{openai2026gpt61sol} & 95.7 & 63.0 & 44.8 & 67.6 & 49.6 & 54.2 & 54.8 & 56.6 & 57.9 & \textbf{56.9} & \textcolor{black!38}{30.4} & \textbf{81.3} & 75.5 & \textbf{44.6} & 63.3 & 58.8 & 56.3 \\
\openaiicon GPT-6-luna~\cite{openai2026gpt6luna} & 92.1 & 71.1 & 33.7 & 68.7 & 48.3 & 52.4 & 62.3 & \textcolor{black!38}{52.2} & 58.3 & 48.2 & \textcolor{black!38}{26.1} & 74.2 & 65.3 & 32.8 & 52.6 & 57.6 & 56.6 \\
\midrule
{\color{black!60}\% of items} & 4.6 & 2.6 & 2.6 & 12.2 & 11.7 & 16.0 & 18.8 & 3.8 & 7.5 & 8.4 & 0.4 & 2.0 & 1.0 & 2.6 & 5.8 & 100 & \\
\bottomrule
\end{tabular}
\par\smallskip\parbox{\textwidth}{\scriptsize SEQ: MRI sequence. ANY: any intracranial finding. TYP: type of the main finding. STR: ventricles, atrophy, midline, sella, pineal gland, tonsils. WM: white matter findings. FOC: the largest focal finding and prior surgery. DIS: disease-specific questions. NEW: new lesion. CHG: overall change. SIZ: change in size. RSP: treatment response. MAX, MIN: the study with the largest or smallest tumor. CRS: course of tumor size over three or four studies. DX: working diagnosis.}
\end{table*}

\begin{figure*}[p]
\centering
\includegraphics[width=\textwidth]{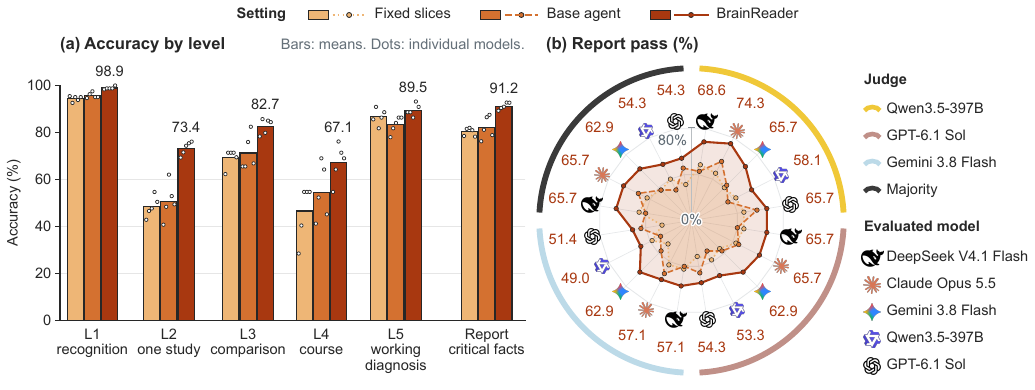}
\caption{\textbf{Complete readings: accuracy by level and report pass under three judges.} (a) Accuracy of the scored answers at each level and the share of critical facts stated correctly in the report. Bars are means over the five models and dots are single models. (b) Share of reports that pass under each judge and under their majority. Outer arcs mark the judge and logos the evaluated model. The printed values are those with \harness, which exceed both other settings for every model under every judge.}
\label{fig:results}
\end{figure*}
\begin{table*}[t]
\centering
\footnotesize
\setlength{\tabcolsep}{3.4pt}
\renewcommand{\arraystretch}{1.05}
\caption{Complete readings of 35 test patients in the three settings, accuracy (\%). \emph{First reading}, \emph{General questions} and \emph{Disease-specific} are the three stages of a reading. \emph{Critical facts} and \emph{Pass} score the free-text report: the share of critical facts stated correctly, averaged over reports, and the share of reports that pass. L1--L5 group the structured answers by level. Qwen3.5-397B rows are the mean of three runs and the other rows one run. Bold: best setting per model. Small: first-reading gain over fixed slices. The bottom row is the number of answers, critical facts or reports.}
\label{tab:longmodels}
\newcommand{\gainsize}{\fontsize{6.5}{7}\selectfont}\definecolor{SetFixed}{HTML}{EEB676}\definecolor{SetBase}{HTML}{D47130}\definecolor{SetHarness}{HTML}{A83810}\definecolor{SetTint}{HTML}{FBF1E6}\definecolor{SetGain}{HTML}{A83810}
\begin{tabular}{ll ccc cc ccccc}
\toprule
 & & \multicolumn{3}{c}{Stage} & \multicolumn{2}{c}{Report} & \multicolumn{5}{c}{Structured answers by level} \\
\cmidrule(lr){3-5}\cmidrule(lr){6-7}\cmidrule(lr){8-12}
Model & Setting & First reading & General questions & Disease-specific & Critical facts & Pass & L1 & L2 & L3 & L4 & L5 \\
\midrule
\qwenicon Qwen3.5-397B & {\color{SetFixed}\rule{0.6em}{0.6em}}\hspace{0.4em}Fixed slices & 51.7\phantom{\,{\gainsize\color{SetGain}+24.3}} & 63.1 & 57.6 & 78.5 & 42.9 & 95.5 & 42.9 & 62.3 & 28.6 & 85.6 \\
 & {\color{SetBase}\rule{0.6em}{0.6em}}\hspace{0.4em}Base agent & 52.1\phantom{\,{\gainsize\color{SetGain}+24.3}} & 62.3 & 59.5 & 76.3 & 35.2 & 94.7 & 40.8 & 65.6 & 41.3 & 78.0 \\
\rowcolor{SetTint} & {\color{SetHarness}\rule{0.6em}{0.6em}}\hspace{0.4em}\harness & \textbf{76.0}\,{\gainsize\color{SetGain}+24.3} & \textbf{76.9} & \textbf{71.9} & \textbf{89.3} & \textbf{58.1} & \textbf{98.4} & \textbf{69.4} & \textbf{78.4} & \textbf{54.8} & \textbf{88.6} \\
\arrayrulecolor{black!25}\midrule\arrayrulecolor{black}
\deepseekicon DeepSeek V4.1 Flash & {\color{SetFixed}\rule{0.6em}{0.6em}}\hspace{0.4em}Fixed slices & 54.8\phantom{\,{\gainsize\color{SetGain}+25.7}} & 67.6 & 71.4 & 81.6 & 48.6 & 92.6 & 46.7 & 71.4 & 40.5 & \textbf{90.9} \\
 & {\color{SetBase}\rule{0.6em}{0.6em}}\hspace{0.4em}Base agent & 54.5\phantom{\,{\gainsize\color{SetGain}+25.7}} & 68.9 & 68.6 & 81.2 & 42.9 & 96.3 & 48.4 & 65.6 & 52.4 & 81.8 \\
\rowcolor{SetTint} & {\color{SetHarness}\rule{0.6em}{0.6em}}\hspace{0.4em}\harness & \textbf{80.5}\,{\gainsize\color{SetGain}+25.7} & \textbf{80.3} & \textbf{72.9} & \textbf{90.4} & \textbf{68.6} & \textbf{98.8} & \textbf{71.6} & \textbf{85.7} & \textbf{64.3} & 88.6 \\
\arrayrulecolor{black!25}\midrule\arrayrulecolor{black}
\openaiicon GPT-6.1 Sol & {\color{SetFixed}\rule{0.6em}{0.6em}}\hspace{0.4em}Fixed slices & 55.1\phantom{\,{\gainsize\color{SetGain}+24.3}} & 70.5 & 70.0 & 82.0 & 45.7 & 95.1 & 47.7 & 71.4 & 54.8 & 81.8 \\
 & {\color{SetBase}\rule{0.6em}{0.6em}}\hspace{0.4em}Base agent & 68.2\phantom{\,{\gainsize\color{SetGain}+24.3}} & 77.0 & 74.3 & 86.5 & 57.1 & 97.5 & 62.1 & 76.0 & 69.0 & 84.1 \\
\rowcolor{SetTint} & {\color{SetHarness}\rule{0.6em}{0.6em}}\hspace{0.4em}\harness & \textbf{79.5}\,{\gainsize\color{SetGain}+24.3} & \textbf{81.6} & \textbf{77.1} & \textbf{91.0} & \textbf{65.7} & \textbf{98.8} & \textbf{74.4} & \textbf{79.9} & \textbf{76.2} & \textbf{86.4} \\
\arrayrulecolor{black!25}\midrule\arrayrulecolor{black}
\anthropicicon Claude Opus 5.5 & {\color{SetFixed}\rule{0.6em}{0.6em}}\hspace{0.4em}Fixed slices & 60.6\phantom{\,{\gainsize\color{SetGain}+20.9}} & 71.3 & 74.3 & 81.0 & 45.7 & 93.8 & 54.7 & 71.4 & 54.8 & 86.4 \\
 & {\color{SetBase}\rule{0.6em}{0.6em}}\hspace{0.4em}Base agent & 61.0\phantom{\,{\gainsize\color{SetGain}+20.9}} & 75.8 & \textbf{81.4} & 87.5 & 57.1 & 95.1 & 53.0 & 82.5 & 64.3 & 86.4 \\
\rowcolor{SetTint} & {\color{SetHarness}\rule{0.6em}{0.6em}}\hspace{0.4em}\harness & \textbf{81.5}\,{\gainsize\color{SetGain}+20.9} & \textbf{82.8} & \textbf{81.4} & \textbf{92.8} & \textbf{74.3} & \textbf{98.8} & \textbf{75.4} & \textbf{85.1} & \textbf{71.4} & \textbf{93.2} \\
\arrayrulecolor{black!25}\midrule\arrayrulecolor{black}
\geminiicon Gemini 3.8 Flash & {\color{SetFixed}\rule{0.6em}{0.6em}}\hspace{0.4em}Fixed slices & 55.8\phantom{\,{\gainsize\color{SetGain}+26.0}} & 70.5 & \textbf{78.6} & 78.3 & 40.0 & 95.1 & 50.5 & 69.5 & 54.8 & 88.6 \\
 & {\color{SetBase}\rule{0.6em}{0.6em}}\hspace{0.4em}Base agent & 54.5\phantom{\,{\gainsize\color{SetGain}+26.0}} & 68.9 & 72.9 & 78.9 & 42.9 & 95.1 & 49.5 & 66.9 & 45.2 & 86.4 \\
\rowcolor{SetTint} & {\color{SetHarness}\rule{0.6em}{0.6em}}\hspace{0.4em}\harness & \textbf{81.8}\,{\gainsize\color{SetGain}+26.0} & \textbf{83.2} & \textbf{78.6} & \textbf{92.7} & \textbf{65.7} & \textbf{100.0} & \textbf{76.1} & \textbf{84.4} & \textbf{69.0} & \textbf{90.9} \\
\arrayrulecolor{black!25}\midrule\arrayrulecolor{black}
\multicolumn{2}{l}{\color{black!60}$n$} & {\color{black!60}292} & {\color{black!60}244} & {\color{black!60}70} & {\color{black!60}175} & {\color{black!60}35} & {\color{black!60}81} & {\color{black!60}285} & {\color{black!60}154} & {\color{black!60}42} & {\color{black!60}44} \\
\bottomrule
\end{tabular}
\end{table*}

\paragraph{Uneven single-step accuracy.}
\label{sec:fixed-results}
\label{sec:rq1}
Single-step accuracy on fixed slices varied widely, and twelve of the 18 models exceeded the majority baseline with patient-level 95\% intervals above zero (\cref{tab:fixed} and Appendix~D).
The five highest models reached 57.6--61.6\%.
They identified the MRI sequence in 88--98\% of items but reached only 46--54\% on white matter findings (33.5\% baseline).
Across 135 normal and 135 abnormal studies, five models flagged 87.4--97.8\% of abnormal studies and called only 7.4--29.6\% of normal studies normal.
Four other models called 91.9--100\% of normal studies normal and detected only 9.6--34.1\% of abnormal studies.
Benchmarks restricted to lesion cohorts miss this constant-answer bias.

\paragraph{Dependence on the images.}
\label{sec:ablations}
Removing the images dropped single-step accuracy across three tested models to 41.7--44.6\%, near the majority baseline (Appendix~D).
Showing only the latest study on all 2{,}635 longitudinal questions across L3 and L4 reduced the accuracy of Gemma 4 31B from 53.5\% to 45.1\% (45.8\% baseline).

\begin{figure}[!ht]
\centering
\includegraphics[width=\columnwidth]{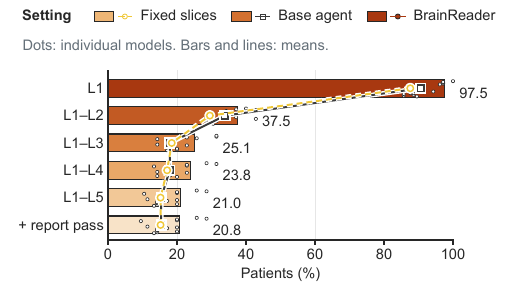}
\caption{\textbf{Patients with every answer correct, 35 complete readings.} Share of patients with every scored answer correct at all levels up to the one shown, as bars for \harness and as lines for the base agent and fixed slices. The last step also requires the report to pass.}
\label{fig:patients}
\end{figure}

\paragraph{Step-to-report attrition.}
On complete readings with fixed slices, the five models stated 78.3--82.0\% of the critical facts, yet only 40.0--48.6\% of their reports passed (\cref{tab:longmodels}).
First-reading accuracy reached only 51.7--60.6\%, and accuracy by level was lowest on L2 single-study findings (42.9--54.7\%) and on L4 course questions (28.6--54.8\%) (\cref{fig:results}a).
The share of patients with every scored answer correct fell from 87.6\% at L1 to 29.5\% after L2 and 15.2\% through L5 (\cref{fig:patients}).
In answer to RQ1, frontier VLMs on fixed slices recognized isolated findings, but their accuracy fell on single-study measurement and on change across visits, and fewer than half of their reports passed.

\subsection{From base agent to \harness (RQ2)}
\label{sec:layer3}
\label{sec:readings}

\paragraph{Volumes and code alone.}
Under the base agent, first-reading accuracy changed by $-$1.4 to $+$0.3 points for four of the five models, and all four patient-level 95\% intervals spanned zero (\cref{tab:longmodels} and Appendix~E).
GPT-6.1 Sol was the sole exception on the first reading and gained 13.0 points [2.0, 25.2] to reach 68.2\%.

\paragraph{Gains with \harness.}
The base agent with \harness raised first-reading accuracy in all five models by 20.9 to 26.0 points over fixed slices, to 76.0--81.8\%, with all five 95\% intervals above zero (\cref{tab:longmodels} and Appendix~E).
Paired gains over the base agent ranged from 11.3 to 27.4 points.
Five-model mean accuracy rose from 48.5\% on fixed slices to 73.4\% with \harness at L2, and from 46.7\% to 67.1\% at L4 (\cref{fig:results}a).
On the first reading, the open-weight Qwen3.5-397B and DeepSeek V4.1 Flash with \harness reached 76.0\% and 80.5\%, compared with 55.1--60.6\% for the three closed-source models on fixed slices.

\paragraph{Higher report pass rates.}
With \harness, report pass rates rose in all five models, to 58.1--74.3\% (\cref{tab:longmodels}).
Stated critical facts reached 89.3--92.8\%, a paired gain of 8.9 to 14.4 points over fixed slices (Appendix~E).
Every gain of \harness kept its sign under all three judges and under their majority (\cref{fig:results}b).
In answer to RQ2, 3D volumes and code alone brought no significant first-reading gain for four of the five models, whereas adding \harness raised first-reading accuracy and report pass rates in all five.

\section{Conclusion}
\label{sec:discussion}
\label{sec:conclusion}

Across 18 datasets, \bench joins a routine clinical population with public disease cohorts along a radiologist's sequence from single-step questions to scored reports.
In complete readings, the same model reads the same patients across three settings: fixed slices, a base agent and a base agent with \harness.
On fixed slices, vision-language models answered many single-step questions, but their accuracy fell on measurement and on change across visits, and fewer than half of their longitudinal reports passed.
As a base agent, four of five models stayed near their fixed-slice score on the first reading.
The base agent with our \harness raised all five models by 21 to 26 points over fixed slices on the first reading.
We release the task cards, \harness, the scoring code and the public-dataset questions, with scope, limitations and release details in Appendix~G.

{
    \small
    \bibliographystyle{ieeenat_fullname}
    \bibliography{main}
}
\clearpage
\raggedbottom
\widowpenalty=10000 \clubpenalty=10000
\makeatletter \@secpenalty=0 \@beginparpenalty=0 \@endparpenalty=0 \@itempenalty=0 \makeatother
\setcounter{table}{0}
\renewcommand{\thetable}{A\arabic{table}}
\twocolumn[{\centering
  {\Large \textbf{Appendix}\\}
  \vspace{1.0em}
  \providecommand{\yesmark}{\textcolor{MarkYes}{\ding{51}}}
\providecommand{\partmark}{\textcolor{MarkYes!62}{(\ding{51})}}
\providecommand{\nomark}{\textcolor{black!30}{\ding{55}}}
\definecolor{MarkYes}{HTML}{A83810}
\definecolor{BenchRow}{HTML}{FBEBD9}
{\footnotesize
\setlength{\tabcolsep}{3.5pt}
\renewcommand{\arraystretch}{1.02}
\captionof{table}{\bench among medical imaging benchmarks and resources. \emph{Multi-visit}: several studies of one patient to compare. \emph{3D}: full 3D studies, with \partmark{} for selected slices or a mix of 2D and 3D. \emph{Report}: a free-text radiology report is scored, with \partmark{} for open-ended answers or captions. \emph{Agent}: models are evaluated with interactive tools. Scale is in the unit of each source.}
\label{tab:positioning}
\begin{tabular}{@{}l l cccc l@{}}
\toprule
Benchmark or resource & Scale & Multi-visit & 3D & Report & Agent & Primary task \\
\midrule
\rowcolor{black!5}\multicolumn{7}{@{}l}{\emph{2D medical VQA and report benchmarks}} \\
VQA-RAD~\cite{lau2018vqarad} & 315 images, 3.5k QA & \nomark & \nomark & \partmark & \nomark & 2D VQA \\
PathVQA~\cite{he2020pathvqa} & 5k images, 33k QA & \nomark & \nomark & \partmark & \nomark & pathology VQA \\
SLAKE~\cite{liu2021slake} & 642 images, 14k QA & \nomark & \nomark & \partmark & \nomark & bilingual VQA \\
MIMIC-CXR~\cite{johnson2019mimiccxr} & 65k patients, 227k studies & \yesmark & \nomark & \yesmark & \nomark & chest X-ray report generation \\
CheXpert~\cite{irvin2019chexpert} & 65k patients, 224k images & \partmark & \nomark & \nomark & \nomark & chest X-ray classification \\
ReXrank~\cite{zhang2024rexrank} & 10k studies & \nomark & \nomark & \yesmark & \nomark & chest X-ray report leaderboard \\
Medical-Diff-VQA~\cite{hu2023medicaldiffvqa} & 164k pairs, 700k QA & \yesmark & \nomark & \partmark & \nomark & chest X-ray pair VQA \\
MS-CXR-T~\cite{bannur2023learning} & 1.3k pairs, 361 sentences & \yesmark & \nomark & \nomark & \nomark & temporal chest X-ray classes \\
Chest ImaGenome~\cite{wu2021chestimagenome} & 242k scene graphs & \yesmark & \nomark & \nomark & \nomark & chest X-ray progression \\
OmniMedVQA~\cite{hu2024omnimedvqa} & 118k images, 128k QA & \nomark & \nomark & \nomark & \nomark & multi-domain VQA \\
Med-Flamingo evaluation~\cite{moor2023medflamingo} & about 1k items & \nomark & \nomark & \partmark & \nomark & few-shot VQA \\
\rowcolor{black!5}\multicolumn{7}{@{}l}{\emph{3D medical imaging benchmarks}} \\
CT-RATE~\cite{hamamci2024ctrate} & 21k patients, 25.7k volumes & \nomark & \yesmark & \yesmark & \nomark & chest CT report generation \\
M3D-Bench~\cite{bai2024m3d} & 120k pairs, 662k instr. & \nomark & \yesmark & \yesmark & \nomark & 3D CT VQA and reports \\
RadFM, RadBench~\cite{wu2025radfm} & 13M 2D and 615k 3D scans & \nomark & \partmark & \yesmark & \nomark & 2D and 3D VQA and reports \\
3D-RAD~\cite{tang20253drad} & 170k QA & \yesmark & \yesmark & \partmark & \nomark & longitudinal 3D CT VQA \\
Decipher-MR~\cite{ge2025deciphermr} & 22k studies, 200k series & \nomark & \yesmark & \nomark & \nomark & 3D MRI diagnosis and retrieval \\
\rowcolor{black!5}\multicolumn{7}{@{}l}{\emph{Brain MRI benchmarks and cohorts}} \\
AutoRG-Brain~\cite{lei2024radgenomebrain} & 1{,}007 cases, 3{,}408 pairs & \nomark & \yesmark & \yesmark & \nomark & grounded brain report generation \\
BrainMD~\cite{wang2024brainmd} & 2{,}453 studies & \partmark & \partmark & \nomark & \nomark & slice-selected VQA \\
MM-NeuroOnco~\cite{guo2026mmneuroonco} & 24.7k slices, 200k instr. & \nomark & \nomark & \partmark & \nomark & 2D brain tumor diagnosis \\
OmniBrainBench~\cite{peng2025omnibrainbench} & 9{,}527 QA, 31.7k images & \nomark & \partmark & \partmark & \nomark & multi-stage 2D brain VQA \\
NeuroVLM-Bench~\cite{trojachanec2026neurovlmbench} & 20 models evaluated & \nomark & \nomark & \nomark & \nomark & 2D neurological diagnosis \\
NOVA~\cite{bercea2025novabenchmarkanomalylocalization} & 906 scans & \nomark & \nomark & \partmark & \nomark & rare anomaly localization \\
BraTS~\cite{menze2015brats} & about 4{,}500 cases & \partmark & \yesmark & \nomark & \nomark & tumor segmentation \\
OASIS-3~\cite{lamontagne2019oasis3} & 1{,}378 patients, 2{,}842 sessions & \yesmark & \yesmark & \nomark & \nomark & aging and dementia cohort \\
ADNI, TADPOLE~\cite{marinescu2020tadpole} & 1{,}677 patients & \yesmark & \yesmark & \nomark & \nomark & biomarker forecast \\
\benchone~\cite{braintrace2026} & 7{,}273 questions & \yesmark & \partmark & \partmark & \nomark & longitudinal brain MRI VQA \\
\rowcolor{black!5}\multicolumn{7}{@{}l}{\emph{Agents with tools}} \\
MedFlowBench~\cite{shen2026medflowbench} & 1{,}459 cases & \partmark & \yesmark & \nomark & \yesmark & viewer agents, brain, lung, breast \\
ABRA~\cite{abra2026} & 655 tasks & \partmark & \partmark & \nomark & \yesmark & tool agents, lung, breast \\
Erdur~\etal~\cite{erdur2026agentic} & 1{,}608 queries & \yesmark & \yesmark & \partmark & \yesmark & agents on brain tumor MRI \\
\midrule
\rowcolor{BenchRow}\textbf{\bench} & \textbf{10{,}262 questions, 35 readings} & \yesmark & \yesmark & \yesmark & \yesmark & brain MRI reading route to report \\
\bottomrule
\end{tabular}\par}

  \vspace{1.5em}
}]

\appendix
\crefname{appendix}{Appendix}{Appendices}
\Crefname{appendix}{Appendix}{Appendices}
\crefalias{section}{appendix}
\crefalias{subsection}{appendix}

\noindent In this appendix, sections carry letters, tables carry the prefix A, and figures continue the numbering of the main paper. A reference without a letter, such as \cref{tab:longmodels} or \cref{sec:harness}, points to the main paper.

\section{Benchmark and question types}
\label{app:sec:cards}

\paragraph{Comparison with existing benchmarks.}
\Cref{tab:positioning} places \bench among 29 medical imaging benchmarks and resources and extends \cref{tab:related}. Its four marks record whether a resource has several visits of one patient, gives full 3D studies, scores a free-text radiology report, and evaluates models with interactive tools. \bench combines the four on brain MRI.

\paragraph{Task cards.}
Every question in the benchmark comes from a task card. A card fixes the wording, the answer options, and the rule that says which studies get the question and which are skipped. It also holds the scoring rule, the checks against leakage, and one evidence line per source naming the file or report field and its producer. Each card has at least three paraphrases of its question with the same meaning. The paraphrase shown is chosen by a hash of the study identifier. The single-step test set uses 45 cards, of which 41 are single choice, two are multi-select and two ask for a measurement in bands. By level, 9.8\% of the questions are at L1, 58.7\% at L2, 20.0\% at L3, 5.6\% at L4 and 5.8\% at L5. The complete reading adds the report card, which is free text.

A few conventions hold across cards. Options are the card's full category set. In source data, one answer is often very common (98\% of reports describe no midline shift). We therefore sample test questions by reference answer, giving each answer an equal share of the card's limit. An answer with fewer eligible studies contributes all of them. Leftover places are filled in proportion to the remaining studies. Measurement cards are sampled across the range of the measured value. Every question comes from a real study with its own reference, without manufactured negatives. We report balanced accuracy (mean per-class accuracy) beside accuracy. Counts and measurements use four half-open numeric bands with no tolerance. A study is skipped when a computed diameter lands in different bands depending on whether it is taken between voxel centers or voxel edges. A study is also skipped when a computed volume is within 5\% of a band edge. The general size-change question (L3) counts an increase at a volume ratio of at least 1.40 or a diameter gain of at least 20\%. It counts a decrease at a volume ratio of at most 0.35 or a diameter loss of at least 20\%. Anything between is unchanged. Every closed question ends with \emph{cannot determine}, which is never the reference. A stem never names the attribute it asks about. A side question says only ``the largest focal finding'', while a size or diagnosis question may name the location. Two studies are called Study~1 and Study~2 and carry no dates. Single-step questions give the age and sex, and complete readings also give the reason for the examination verbatim when the source has it.

\paragraph{Question types.}
\label{sec:app-qtypes}
\Cref{tab:qtypes} lists the 45 single-step question types, following the numbering of \cref{fig:route}, with their level, answer form and reference source. Each reference comes from a radiology report, from the masks and tables of a public dataset, or from the series metadata.

\begin{table*}[t]
\centering
\footnotesize
\setlength{\tabcolsep}{4pt}
\renewcommand{\arraystretch}{1.02}
\caption{The 45 single-step question types, numbered as in \cref{fig:route} and grouped by level. \emph{Opt.} counts the answer options, \emph{cannot determine} included. A dot marks where the reference answer comes from: the radiology report, or the masks and tables of a public dataset. Questions are single choice unless marked \textsuperscript{m} (multi-select) or \textsuperscript{b} (a measurement in bands). The reference of question 1 is the series metadata.}
\label{tab:qtypes}
\begin{minipage}[t]{0.47\textwidth}
\centering
\begin{tabular}[t]{@{}r@{\hspace{6pt}}l c c c@{}}
\toprule
\# & Question type & Opt. & Report & Masks, tables \\
\midrule
\multicolumn{5}{@{}l}{\cellcolor{black!6}\textbf{L1}\hspace{0.5em}Recognition} \\
1 & Sequence & 5 &  &  \\
2 & Any finding & 3 & $\bullet$ &  \\
3 & Finding type & 11 & $\bullet$ &  \\
\multicolumn{5}{@{}l}{\cellcolor{black!6}\textbf{L2}\hspace{0.5em}Structures} \\
4 & Ventricular size & 3 & $\bullet$ &  \\
5 & Cerebral atrophy & 3 & $\bullet$ &  \\
6 & Cerebellar atrophy & 3 & $\bullet$ &  \\
7 & Midline shift & 3 & $\bullet$ &  \\
8 & Sellar status & 4 & $\bullet$ &  \\
9 & Pineal cyst & 4 & $\bullet$ &  \\
10 & Tonsillar descent & 3 & $\bullet$ &  \\
\multicolumn{5}{@{}l}{\cellcolor{black!6}\textbf{L2}\hspace{0.5em}White matter} \\
11 & Abnormality & 3 & $\bullet$ &  \\
12 & Lesion burden & 4 & $\bullet$ &  \\
13 & Location\textsuperscript{m} & 4 & $\bullet$ &  \\
14 & Side & 4 & $\bullet$ &  \\
15 & Volume & 5 &  & $\bullet$ \\
16 & Cause & 4 & $\bullet$ &  \\
\multicolumn{5}{@{}l}{\cellcolor{black!6}\textbf{L2}\hspace{0.5em}Focal finding} \\
17 & Compartment & 3 & $\bullet$ &  \\
18 & Side & 4 & $\bullet$ & $\bullet$ \\
19 & Region & 6 & $\bullet$ &  \\
20 & Size\textsuperscript{b} & 5 & $\bullet$ & $\bullet$ \\
21 & Count & 4 & $\bullet$ &  \\
22 & Signal & 4 & $\bullet$ &  \\
23 & Prior surgery & 3 & $\bullet$ &  \\
\bottomrule
\end{tabular}
\end{minipage}
\hfill
\begin{minipage}[t]{0.47\textwidth}
\centering
\begin{tabular}[t]{@{}r@{\hspace{6pt}}l c c c@{}}
\toprule
\# & Question type & Opt. & Report & Masks, tables \\
\midrule
\multicolumn{5}{@{}l}{\cellcolor{black!6}\textbf{L2}\hspace{0.5em}Disease-specific} \\
24 & Enhancing tumor volume & 5 &  & $\bullet$ \\
25 & Necrosis & 3 &  & $\bullet$ \\
26 & Residual tumor & 3 &  & $\bullet$ \\
27 & Lesion volume & 5 &  & $\bullet$ \\
28 & Edema & 5 &  & $\bullet$ \\
29 & Lacunes & 3 &  & $\bullet$ \\
30 & FCD side & 3 &  & $\bullet$ \\
31 & FCD lobes\textsuperscript{m} & 6 &  & $\bullet$ \\
32 & Hippocampus & 3 & $\bullet$ &  \\
33 & FCD present & 3 &  & $\bullet$ \\
34 & Subdural collection & 3 & $\bullet$ &  \\
35 & Subdural thickness\textsuperscript{b} & 5 & $\bullet$ &  \\
36 & Chiasm compression & 3 & $\bullet$ &  \\
37 & Transependymal flow & 3 & $\bullet$ &  \\
\multicolumn{5}{@{}l}{\cellcolor{black!6}\textbf{L3}\hspace{0.5em}Two-study comparison} \\
38 & New lesion & 3 & $\bullet$ &  \\
39 & Overall change & 5 & $\bullet$ &  \\
40 & Size change & 4 & $\bullet$ & $\bullet$ \\
41 & Treatment response & 5 &  & $\bullet$ \\
\multicolumn{5}{@{}l}{\cellcolor{black!6}\textbf{L4}\hspace{0.5em}Multi-visit course} \\
42 & Peak-burden visit & 5 &  & $\bullet$ \\
43 & Lowest-burden visit & 4 &  & $\bullet$ \\
44 & Longitudinal course & 11 &  & $\bullet$ \\
\multicolumn{5}{@{}l}{\cellcolor{black!6}\textbf{L5}\hspace{0.5em}Working diagnosis} \\
45 & Leading diagnosis & 29 & $\bullet$ &  \\
\bottomrule
\end{tabular}
\end{minipage}
\end{table*}

\section{Construction and references}
\label{app:sec:construction}

\subsection{Sources}
\label{app:sec:sources}

\paragraph{Routine population.}
On MR-RATE~\cite{mrrate2026}, the general findings, the working diagnosis, the comparison questions and the reference report come from the radiology report. MR-RATE has 98{,}334 brain MRI studies from 83{,}425 patients in routine practice. Each study has a radiology report with findings and impression sections and, where the referrer wrote one, the reason for the examination. The population has a median age of 42, and about a third of the reports describe no intracranial finding. For 14{,}909 pairs of adjacent studies of the same patient, the report compares the two, as required for the comparison questions. T1, T2 and FLAIR are present in about 93\% of studies and a rigidly registered atlas-space version in about 96\%, so almost every study can enter every setting.

\paragraph{Public datasets.}
The public-dataset questions come from 17 brain MRI datasets with expert or software segmentations, measurement tables and ratings (\cref{tab:sources}). Before writing any card we listed what each dataset holds, with the file, the label values, who produced them and what question they could support. A dataset enters a card only through an item on that list. Software-generated references are used as the dataset provides them and the software is withheld from the agent (\cref{sec:goals}). Normal studies come from the routine population, where a radiologist read each one.

\subsection{Report references}
\label{app:sec:extraction}

Answers from MR-RATE reports are extracted from the text, so each kept answer must lead back to a sentence. A locally hosted open-weight language model, Qwen3.5-397B~\cite{qwen2026qwen35}, reads the report against the card rules and returns an answer with the sentence that supports it. For the focal-finding cards, it first lists every lesion with its size, and the largest is chosen before the question is answered. The sentence is then checked to appear verbatim in the report, and a separate call of the same model judges whether the sentence supports the answer. During card development on the example split, a model from a different provider adjudicated samples of the extracted answers. For eight cards, including main finding type, focal count, overall change and microbleed presence, every item kept so far undergoes a further check by the same open-weight model with reasoning enabled. Any item that the model rejects or rates below 70\% confidence is dropped. A failure at any step drops the item.

The extraction rules were revised over several rounds on the example split, and the retained test items were then reviewed by two physicians and one AI research scientist. Because the report is the reference, unstated details are never inferred. The descriptor ``multiple'' does not become a count, and a diameter does not become a volume. A structure the report does not mention is not treated as normal. A report that calls the same structure both normal and abnormal is skipped. A normal statement counts as the answer.

\subsection{Mask and table references}
\label{app:sec:maskref}

For public sources, answers are computed from the dataset's own files using the rule written on the card. For a segmentation, the mask and the image must share the same geometry. The target is the largest connected component, and the study is skipped as ambiguous when the second-largest component has at least 80\% of the target's volume. A diameter is the greatest distance between two target voxels in physical millimeters, and a volume is voxel count times voxel volume. Side is decided against the dataset's midline. At least 95\% of the target on one side gives that side, at least 20\% on each side gives bilateral, and anything between is skipped. Thin sheets along the brain surface are not focal findings and are skipped.

A mask names only what its dataset labeled, which need not be the largest finding in the study. Where a source labels one disease and we cannot confirm that no larger finding exists, that source is used only for cards whose stem names the target lesion. That source is excluded from ``largest focal finding'' cards. Comparison questions use the immediately preceding study of the same patient unless the report names another, and skip pairs with surgery in between.

\subsection{Inputs and splits}
\label{app:sec:inputs}

Inputs are generated once per study and shared by all settings. For fixed slices, each sequence is the first native axial series (otherwise the first series in any plane, which is kept and flagged). The series is windowed on the brain voxels of the whole series, scaled to square pixels, and rendered in radiological orientation. It is then placed in a panel with no crop, line, overlay or informative file name. MR-RATE panels hold T1, T2 and FLAIR, whereas public datasets with a post-contrast T1 use a $2\times2$ panel with T1 and T1c above and T2 and FLAIR below. Any missing sequence is left as a black cell and flagged. Studies lacking T1, T2, FLAIR or the atlas version are excluded and logged. The agent receives one T1, one T2 and one FLAIR series per study, and the post-contrast T1 where the dataset labels it, with neutral file names and headers cleared of text. Further series are held back and returned only on request with \harness (\cref{app:sec:running}). Labels, masks, dates, patient identifiers and source paths are withheld from every setting, and reports are provided only as stated in \cref{sec:harness}.

\begin{figure*}[t]
\centering
\includegraphics[width=\textwidth]{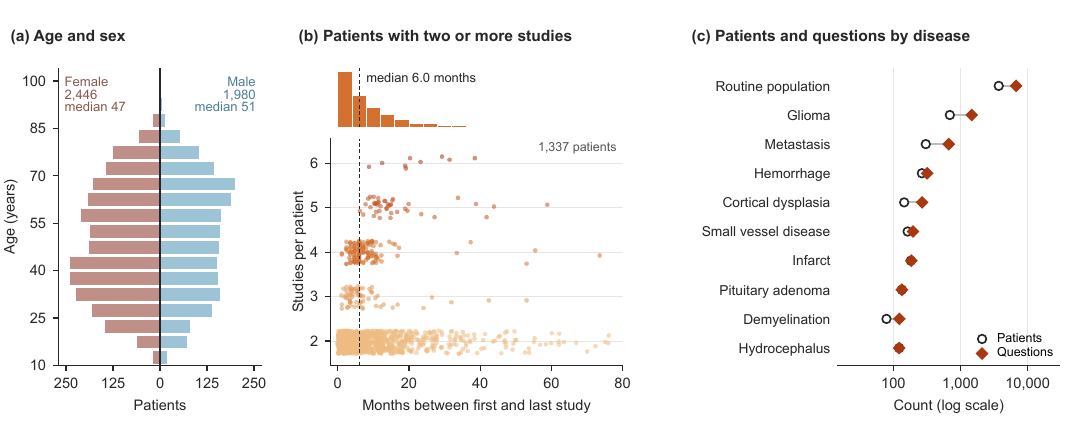}
\caption{\textbf{Patients in the fixed-slice test set.} (a) Population pyramid in five-year age bins for the 4{,}426 patients with a recorded age (female bars left, male bars right). (b) Studies per patient (2 to 6, vertically jittered) against months between first and last study in the questions for 1{,}337 patients. Each dot is one patient, with a histogram of intervals on top and a dashed line at the median of 6.0 months. (c) Patients as open circles and questions as filled diamonds on a logarithmic axis for the routine population and diseases with single-step questions. The routine population row covers general findings and the working diagnosis, and patients who also have disease-specific questions are counted in the corresponding disease row as well.}
\label{fig:cohort}
\end{figure*}

Each dataset is split by a salted hash of the patient identifier. Ten percent of patients form the example split, used for writing cards and checking rules. The rest form the test split, from which all scored questions and readings come. The split was fixed before any card was written and does not change when patients are added. Each card yields at most one question per patient. Every attempted, excluded and retained item is recorded with the reason for exclusion. The fixed-slice test set has 10{,}262 questions from 5{,}483 patients and 45 question types, with the number at each level in \cref{tab:fixedci}. The patient cohort is summarized in \cref{fig:cohort}, with a median age of 47 years for females and 51 years for males. Among 1{,}337 patients with two or more studies, the median interval is 6.0 months and the longest is 76 months.

\section{Evaluation protocol and scoring}
\label{app:sec:protocol}

\subsection{Running the route}
\label{app:sec:running}

The same model is run in three settings, which receive identical sequences for each study and use a common scoring rule:
\begin{itemize}[leftmargin=*,itemsep=0pt,topsep=2pt]
\item \emph{fixed slices}: up to sixteen axial levels ($z=-50$ to $+65$\,mm, about 7.7\,mm apart) with T1, T2 and FLAIR side by side for every study, eight levels per study in comparison questions, no tools;
\item \emph{base agent}: the 3D volumes, a shell, Python and an image viewer;
\item \emph{base agent with \harness}: the same, plus the 18 tools and the reading guide of \harness (\cref{sec:app-harness}).
\end{itemize}
A single-step question (L1 to L5) uses one call on fixed slices. The prompt provides the panels, a sentence stating how the levels are ordered and which sequence is in which cell, and the question with its options, and the model returns one option. A complete reading (L6) has three stages in every setting. The model first writes the report and the structured record and submits them. The general questions appear only after that submission, and the disease-specific questions appear only after the general questions are answered. Neither set can shape the report, and the working diagnosis is fixed before those items are shown. Disease-specific questions are asked even when the diagnosis is wrong, and the diagnosis score and the disease-specific scores are kept apart. On fixed slices the model receives the slices of every study of the patient at the start and submits each stage once. As an agent it works in a directory that holds only that patient's files. A complete reading has a limit of 600 seconds. Reports of earlier studies are available in every setting when the source has them, as it does for the MR-RATE patients. On fixed slices they are part of the prompt, and an agent reads them with a tool.

\paragraph{Requesting examinations.}
With \harness, the agent starts from one series per sequence and can request further series of the same study. These are susceptibility-weighted images, diffusion, and further T1, T2 and FLAIR series, some in other acquisition planes. A series that the study has is added as images. If the study has none, the agent is told so.

\paragraph{Base agent.}
The base agent has the shell, Python and the viewer, and it can read the report of an earlier study and submit a stage. It lacks the medical tools, the reading guide and the request action. It is evaluated on the same complete readings.

\paragraph{Budgets.}
Each agent episode has a step, token and wall-clock limit stated in the prompt. Near a limit, the model is told to write its answer. Before a scored run, each model is checked on one item to confirm that it received and used all images or all volumes.

\subsection{Scoring}
\label{app:sec:scoring}

\paragraph{Closed questions.}
A single-choice answer is correct only when it matches the reference option exactly. The agent gives measurements in millimeters or milliliters, and that value is converted to the card's band and scored like the fixed-slice answer. A multi-select answer (white matter location, FCD lobes) is correct only when the chosen set equals the reference set. The working diagnosis is scored on its rank-1 answer. \emph{cannot determine} is an abstention that counts as wrong and is never the reference. A reading that ends without a submission counts as wrong throughout. Every structured answer is scored as wrong, and the report does not pass.

\paragraph{Report.}
The free-text report of a complete reading is scored against the reference facts of the patient by a judge model, Qwen3.5-397B, that sees only the report and the fact list. Each fact is labeled as stated correctly, not stated or contradicted. Five severe errors are counted when tied to a contradicted fact. These errors are a reversed side, a missed main finding, an invented lesion, a normal study called abnormal, and an abnormal study called normal. Critical facts cover study normality, the main finding, the diagnosis, the side, and change or new lesions. The 35 readings have 175 critical facts. The critical-fact score of a setting is the share of critical facts stated correctly in each report, averaged over the reports. A report passes when every critical fact is stated correctly and it has no severe error. A finding that the reference does not mention is logged without penalty, because the reference covers only what the radiologist wrote or the dataset labeled. The reports behind \cref{tab:longmodels} were also scored by two further judges and combined by majority (\cref{sec:app-judges}), and two clinical experts rated a sample of answers and reports (\cref{sec:app-human}).

\subsection{Run settings of the closed-source models}
\label{sec:app-closed}

GPT-6-luna and Claude Opus 5.5 were run with their default reasoning settings. GPT-6.1 Sol was run with the reasoning effort set to high, and Gemini 3.8 Flash was run with the model set to \texttt{gemini-3.8-flash-medium}. For every model, each item is one new request that carries the system text, the user text and the images of the benchmark in a single message, without tools. Among the open-weight models, Muse Glimmer 30B cannot turn its reasoning off and was run with the reasoning strength set to low.

\subsection{Run settings of the complete readings}
\label{sec:app-runs}

All complete readings in the main table use the same task text and the same version of \harness.
Qwen3.5-397B and Gemini 3.8 Flash run through an API with native tool calling. As agents, GPT-6.1 Sol and Claude Opus 5.5 run with a context limit of 400{,}000 tokens, and Claude Opus 5.5 with the reasoning effort set to high. DeepSeek V4.1 Flash ran on a local server with native tool calling and reasoning enabled. It ran under the output limit per turn, the context limits and the evaluation code of the Qwen3.5-397B runs. Each of its three settings was run once.

\tabinput[t]{sec/tab_fixed_ci}

\subsection{Prompts}
\label{sec:app-prompts}

The system prompt and the user message template of the fixed-slice setting are reproduced verbatim below, with the template filled per question. The template contains age and sex when both are known, a sentence describing the image layout, the card's premise when present, the question and options. The prompt of the report judge follows, and \cref{sec:app-example} gives the task text of one complete reading.

\begin{promptbox}[System prompt]
You are reading brain MRI images. Answer the question from the images only.\\
Images are in standard reading orientation: image left is the patient's right.\\
Reply with one JSON object and nothing else: \pmono{\{"answer": "<the exact text of one option>"\}}
\end{promptbox}

\begin{promptbox}[User message]
\pmono{\{known\}} \pmono{\{layout\}} \pmono{\{premise\}} \pmono{\{question\}}\\
Options:\\
\pmono{\{options\}}

Each option is one line: - \pmono{\{option\}}

Multi-select questions add: Choose every option that applies; reply with a JSON list of option texts.
\end{promptbox}

\begin{promptbox}[Fields]
\pmono{\{known\}}: Known about this person: \pmono{\{age\}}-year-old \pmono{\{sex\}}.

\pmono{\{layout\}}, one study, routine population: These 16 images are axial levels of one study, from inferior to superior. Each image shows one level as T1, T2 and FLAIR, left to right.

\pmono{\{layout\}}, two studies, routine population: The first 8 images are Study 1 and the last 8 are Study 2, each from inferior to superior. Each image shows one level as T1, T2 and FLAIR, left to right.

\pmono{\{layout\}}, one series: This is one slice of one series, in standard reading orientation.

\pmono{\{layout\}}, one study, public dataset: These 16 images are axial levels of one study, from inferior to superior. Each image shows one level as a 2 by 2 panel: T1 and post-contrast T1 on top, T2 and FLAIR below. A black cell means that sequence is missing.

\pmono{\{layout\}}, two studies, public dataset: The first 8 images are Study 1 and the last 8 are Study 2, each from inferior to superior. Each image shows one level as a 2 by 2 panel: T1 and post-contrast T1 on top, T2 and FLAIR below. A black cell means that sequence is missing.

\pmono{\{layout\}}, three or more studies, public dataset: These 16 images are axial levels from inferior to superior. Each image shows one level in every supplied study: the columns are the studies in time order, Study 1 on the left, and the rows from top to bottom are T1, post-contrast T1, T2 and FLAIR. A black cell means that sequence is missing.
\end{promptbox}

\begin{promptbox}[Judge, system prompt]
You audit a radiology report written by an AI system against a list of reference facts about the same brain MRI examination. You do not see the images or the radiologist's report.

Judge only what the report states. Do not reward fluent wording, and do not use your own medical opinion about the case: the reference facts are the only standard.

Reply with one JSON object and nothing else.
\end{promptbox}

\begin{promptbox}[Judge, user message]
REPORT TO AUDIT:

\pmono{<the report>}

REFERENCE FACTS:

\pitem{\pmono{<fact id>}: \pmono{<statement>}, one line per fact, with accepted wordings and the tolerance of a number when the fact has them}

For each reference fact give one label:

\pitem{\pmono{"stated\_correct"}: the report states this fact or a clinically equivalent statement about the same study. Accepted wordings are listed with some facts. For a number, the report's value must be within the stated tolerance.}

\pitem{\pmono{"contradicted"}: the report makes a statement about the same property of the same study and it disagrees with the fact (the other side, the opposite or a different direction of change, a different diagnosis or main finding, a value outside the tolerance, \pmono{"no new lesion"} when there is one, \pmono{"normal"} when the fact names a finding, and so on).}

\pitem{\pmono{"not\_stated"}: the report does not address this property for that study, or is too vague to tell (generic wording such as \pmono{"abnormal signal"} does not satisfy a fact that names a side, a size, a direction or a diagnosis).}

Facts name a study (Study 1 is the oldest; the highest number is the current study). A statement about another study does not count for that fact. A report may describe a comparison as \pmono{"compared with the prior study"}; that prior is the study just before the current one unless the report names another.

If the report hedges between two values and only one matches the fact, use \pmono{"contradicted"} when it prefers the other value and \pmono{"not\_stated"} when it prefers neither. A differential list counts as stating the diagnosis only if the reference diagnosis is the leading or favoured one.

Then list:

\pitem{\pmono{"severe\_errors"}: entries}

\begin{promptcode}

\pclb{\{"type": one of left\_right\_reversal, main\_finding\_missed, lesion\_invented, normal\_called\_abnormal, abnormal\_called\_normal, "text": the phrase from the report, "against": the fid it contradicts\}.}

\end{promptcode}

\pcont{left\_right\_reversal = the report puts the main finding on the other side. normal\_called\_abnormal = the reference study is normal and the report describes a lesion or calls it abnormal. abnormal\_called\_normal = the report calls an abnormal study normal. main\_finding\_missed = the report does not mention the main finding at all (use the fid of the main-finding or abnormal fact). lesion\_invented = the report describes a lesion the facts say is absent. Do not list anything you cannot tie to a fid.}

\pitem{\pmono{"unsupported"}: statements in the report that a reference fact contradicts, other than those already counted above. Entries \pmono{\{"text": phrase, "against": fid\}}.}

\pitem{\pmono{"extra\_findings"}: findings the report describes that no reference fact covers (these are logged, not penalised). Entries \pmono{\{"text": phrase\}}. At most 8.}

Reply format:

\begin{promptcode}

\pcla{\{"facts": \{"<fid>": "stated\_correct" | "not\_stated" | "contradicted", ...\}, "severe\_errors": [...], "unsupported": [...], "extra\_findings": [...]\}}

\end{promptcode}
\end{promptbox}

\section{Single-step results}
\label{sec:app-single}

\subsection{Patient-level intervals}
\label{sec:app-ci}

\Cref{tab:fixedci} gives the single-step accuracy of every model with a patient-level 95\% interval. We resample patients as units because the questions of one patient are not independent. We use the same 1{,}000 resamples for every model. For the paired difference from the majority baseline, the interval lay above zero for 12 models, fell below zero for 4 and included zero for 2 (Mistral Small 3.2 24B and Qwen3-VL-30B-A3B).

\subsection{Parser and number of answer options}
\label{sec:app-parser}

\Cref{tab:lenient,tab:options} give the fixed-slice accuracy under a lenient parser and by the number of answer options.

\begin{table}[t]
\centering
\footnotesize
\setlength{\tabcolsep}{3pt}
\caption{Fixed-slice accuracy (\%) under the strict parser used for \cref{tab:fixed} and a lenient parser that also accepts a reply naming exactly one option without a JSON object. \emph{JSON} is the share of replies with a valid JSON answer.}
\label{tab:lenient}
\begin{tabular}{@{}lccc@{}}
\toprule
Model & Strict & Lenient & JSON \\
\midrule
\geminiicon Gemini 3.8 Flash & 61.6 & 61.6 & 100.0 \\
\anthropicicon Claude Opus 5.5 & 61.1 & 61.1 & 100.0 \\
\openaiicon GPT-6.1 Sol & 58.8 & 58.8 & 100.0 \\
\gemmaicon Gemma 4 31B & 58.0 & 58.0 & 100.0 \\
\openaiicon GPT-6-luna & 57.6 & 57.6 & 100.0 \\
\deepseekicon DeepSeek V4.1 Flash & 51.9 & 51.9 & 99.2 \\
\qwenicon Qwen3.5-397B & 50.6 & 50.6 & 96.0 \\
\metaicon Muse Glimmer 30B & 48.4 & 48.4 & 100.0 \\
\huatuoicon HuatuoGPT-3-27B & 47.7 & 47.7 & 99.9 \\
\qwenicon Qwen3.8-27B & 46.5 & 46.5 & 99.3 \\
\glmicon GLM-4.6V & 44.8 & 44.8 & 100.0 \\
\internvlicon InternVL3.5-38B & 44.3 & 44.4 & 99.3 \\
\mistralicon Mistral Small 3.2 24B & 42.8 & 42.8 & 100.0 \\
\qwenicon Qwen3-VL-30B-A3B & 41.8 & 41.8 & 99.9 \\
\gemmaicon MedGemma 27B & 40.5 & 40.6 & 98.6 \\
\qwenicon Qwen2.5-VL-32B & 39.8 & 39.8 & 100.0 \\
\qwenicon Qwen3-VL-8B & 39.3 & 39.3 & 98.0 \\
\lingshuicon Lingshu 32B & 36.7 & 39.4 & 96.6 \\
\bottomrule
\end{tabular}
\end{table}

\begin{table}[t]
\centering
\footnotesize
\setlength{\tabcolsep}{3pt}
\caption{Fixed-slice accuracy (\%) by the number of answer options. Multi-select items are scored as correct only when the chosen set equals the reference set. The bottom row is the share of the 10{,}262 items.}
\label{tab:options}
\begin{tabular}{@{}lccccc@{}}
\toprule
 & 2 & 3 & 4 & 5+ & Multi \\
\midrule
Majority baseline & 53.5 & 43.0 & 38.9 & 20.5 & 29.3 \\
\geminiicon Gemini 3.8 Flash & 70.7 & 57.5 & 60.9 & 53.0 & 34.4 \\
\anthropicicon Claude Opus 5.5 & 66.8 & 56.6 & 65.5 & 52.4 & 30.1 \\
\openaiicon GPT-6.1 Sol & 65.0 & 56.7 & 59.2 & 53.8 & 20.1 \\
\gemmaicon Gemma 4 31B & 68.2 & 52.4 & 62.2 & 40.2 & 27.0 \\
\openaiicon GPT-6-luna & 68.3 & 48.2 & 63.0 & 44.1 & 23.6 \\
\deepseekicon DeepSeek V4.1 Flash & 64.7 & 46.3 & 52.6 & 36.4 & 14.7 \\
\qwenicon Qwen3.5-397B & 67.9 & 47.4 & 43.6 & 33.9 & 17.4 \\
\metaicon Muse Glimmer 30B & 56.4 & 45.7 & 48.0 & 39.4 & 19.7 \\
\huatuoicon HuatuoGPT-3-27B & 61.4 & 43.0 & 45.8 & 31.6 & 17.0 \\
\qwenicon Qwen3.8-27B & 59.9 & 42.7 & 43.2 & 31.9 & 21.2 \\
\glmicon GLM-4.6V & 59.0 & 42.5 & 40.2 & 29.6 & 10.4 \\
\internvlicon InternVL3.5-38B & 62.1 & 41.3 & 37.0 & 26.0 & 15.1 \\
\mistralicon Mistral Small 3.2 24B & 56.8 & 38.5 & 39.8 & 28.1 & 10.8 \\
\qwenicon Qwen3-VL-30B-A3B & 60.8 & 33.8 & 34.3 & 27.4 & 28.2 \\
\gemmaicon MedGemma 27B & 56.3 & 35.2 & 35.7 & 26.7 & 11.6 \\
\qwenicon Qwen2.5-VL-32B & 51.4 & 37.3 & 39.0 & 23.2 & 10.0 \\
\qwenicon Qwen3-VL-8B & 60.5 & 34.4 & 28.2 & 25.9 & 2.7 \\
\lingshuicon Lingshu 32B & 57.0 & 29.8 & 28.7 & 21.3 & 3.9 \\
\midrule
{\color{black!60}\% of items} & 32.7 & 24.7 & 27.1 & 13.0 & 2.5 \\
\bottomrule
\end{tabular}
\end{table}

\subsection{What the images contribute}
\label{sec:app-noimage}

\tabinput[tb]{sec/tab_ablation}

We tested what the images contribute to model accuracy (\cref{tab:noimage}).

\paragraph{Without images, models score at the level of the majority baseline.}
We first asked whether the models use the images to answer the single-step questions. We gave Gemma 4 31B, GPT-6-luna and Qwen3.5-397B the questions and their options without the images, removing \emph{cannot determine} so that each model had to choose. Their accuracy fell to 41.7--44.6\%, close to the 42.1\% of the majority baseline. Including the images added 16.3 points for Gemma 4, 13.0 points for GPT-6-luna and 7.5 points for Qwen3.5-397B. On recognition questions (L1), which depended most on the images, scores fell from 66.5--70.9\% to 29.4--35.0\% without them.

\paragraph{Comparison questions need the earlier study.}
We next asked whether comparison answers use the earlier study when a patient has multiple studies. We gave Gemma 4 all 2{,}635 comparison (L3) and course (L4) questions with only the most recent study shown, removing \emph{cannot determine} so that the model had to choose. Its accuracy fell from 53.5\% to 45.1\%, matching the 45.8\% of the majority baseline. On questions about new lesions and overall change, accuracy fell directly to the majority baseline at 55.3\% and 52.5\%. The scores above the majority baseline on these questions therefore come from the earlier images.

\subsection{Normal and abnormal studies}
\label{sec:app-normal}

\Cref{tab:normal} lists, for each of the 18 models of \cref{tab:fixed}, two shares on the question asking whether a study has any intracranial finding. These values, behind the ranges in \cref{sec:fixed-results}, are the shares of 135 abnormal studies the model flagged and 135 normal studies it called normal.

\begin{table}[t]
\centering
\footnotesize
\setlength{\tabcolsep}{5pt}
\caption{The question on any intracranial finding, on 135 abnormal and 135 normal studies of the test split. \emph{Abnormal flagged}: share of the abnormal studies answered as having a finding. \emph{Normal called normal}: share of the normal studies answered as having none. Values are percentages.}
\label{tab:normal}
\begin{tabular}{@{}l cc@{}}
\toprule
Model & Abnormal flagged & Normal called normal \\
\midrule
\multicolumn{3}{@{}l}{\emph{Open-weight general VLMs}} \\
\gemmaicon Gemma 4 31B & 56.3 & 96.3 \\
\deepseekicon DeepSeek V4.1 Flash & 87.4 & 28.9 \\
\qwenicon Qwen3.5-397B & 64.4 & 69.6 \\
\metaicon Muse Glimmer 30B & 41.5 & 89.6 \\
\qwenicon Qwen3.8-27B & 75.6 & 39.3 \\
\glmicon GLM-4.6V & 19.3 & 99.3 \\
\internvlicon InternVL3.5-38B & 65.2 & 64.4 \\
\mistralicon Mistral Small 3.2 24B & 94.8 & 13.3 \\
\qwenicon Qwen3-VL-30B-A3B & 92.6 & 29.6 \\
\qwenicon Qwen2.5-VL-32B & 9.6 & 100.0 \\
\qwenicon Qwen3-VL-8B & 60.0 & 72.6 \\
\midrule
\multicolumn{3}{@{}l}{\emph{Open-weight medical VLMs}} \\
\huatuoicon HuatuoGPT-3-27B & 94.8 & 25.9 \\
\gemmaicon MedGemma 27B & 34.1 & 91.9 \\
\lingshuicon Lingshu 32B & 26.7 & 100.0 \\
\midrule
\multicolumn{3}{@{}l}{\emph{Closed-source VLMs}} \\
\geminiicon Gemini 3.8 Flash & 76.3 & 65.9 \\
\anthropicicon Claude Opus 5.5 & 97.8 & 7.4 \\
\openaiicon GPT-6.1 Sol & 82.2 & 43.7 \\
\openaiicon GPT-6-luna & 75.6 & 66.7 \\
\bottomrule
\end{tabular}
\end{table}

\subsection{Example questions}
\label{sec:app-cases}

\begin{figure*}[t]
\centering
\includegraphics[width=\textwidth]{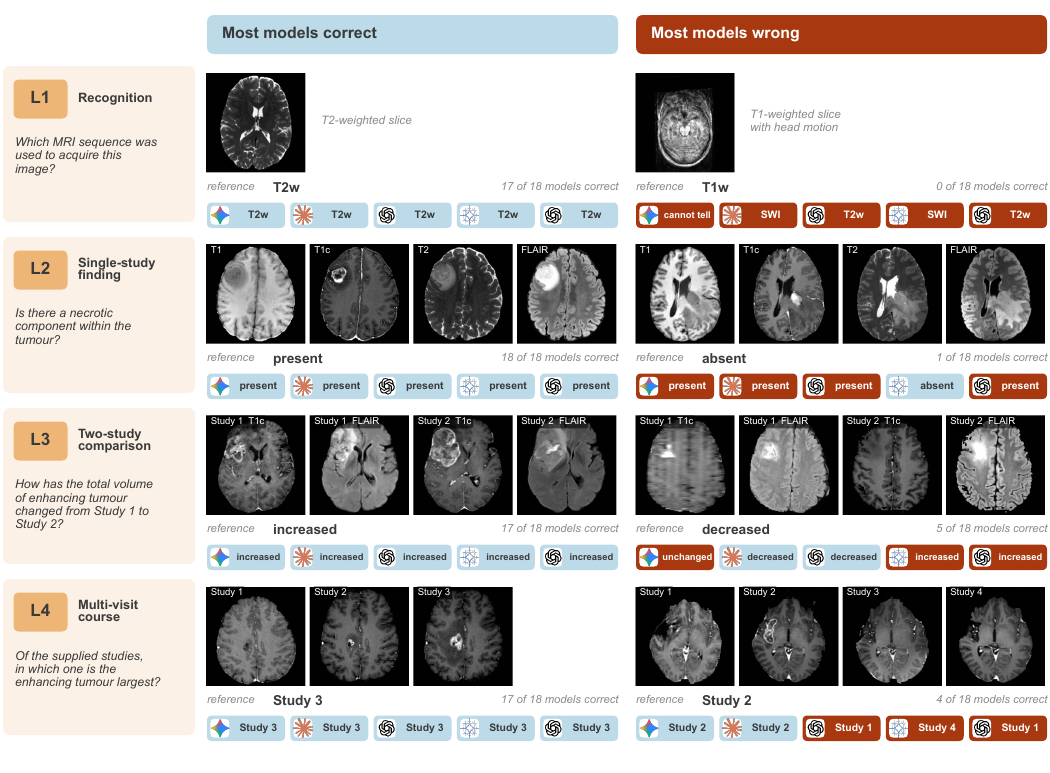}
\caption{\textbf{Single-step questions that most models answered correctly or missed.} Each row is one question type. The tiles are cut from the panels the models received, at one of the 16 levels, and cropped around the head. Under each case are the reference answer, the number of the 18 models that matched it, and the answers of the five highest models of \cref{tab:fixed}: Gemini 3.8 Flash, Claude Opus 5.5, GPT-6.1 Sol, Gemma 4 31B and GPT-6-luna. The questions are shown as the models received them. Images are from UCSF-PDGM~\cite{calabrese2022ucsfpdgm} (L1 left and both L2 cases), MR-ART~\cite{narai2022mrart} (L1 right) and MU-Glioma-Post~\cite{mahmoud2025mugliomapost} (L3 and L4).}
\label{fig:cases}
\end{figure*}

\Cref{fig:cases} shows four pairs of single-step questions on fixed slices, each pair from one question type. Each pair contains an item that most of the 18 models answered correctly and an item that most missed. Every reference in the figure comes from the dataset's own files (\cref{app:sec:maskref}). A T2-weighted slice was recognized by 17 models, and a T1-weighted slice with head motion was recognized by none. All 18 models called a ring-enhancing glioma with a dark core necrotic, and 17 gave the same answer for a solid enhancing tumor whose mask has no necrosis. Growth of an enhancing tumor between two studies was read correctly by 17 models. In the paired item, the enhancement of Study 1 is gone at Study 2 while the FLAIR abnormality remains, and 12 models answered increased. In the last pair, the enhancing tumor is largest at Study 2 by a wide margin (11.2 mL against less than 1 mL at the other three studies), and 14 models chose another study.

\section{Complete readings}
\label{sec:app-l6}

\subsection{Patients}
\label{sec:app-patients}

\paragraph{Selection of the patients.}
The 35 patients come from the test split. Quotas per disease and per dataset were fixed in advance. Patients were taken in the order of a hash of the patient identifier. For MR-RATE, a patient needs at least three dated studies with T1, T2 and FLAIR, a disease and comparison entries supported by the report, and a verification confidence of at least 70. For each public dataset, a patient needs at least three studies with reference answers and must pass that source's filters on series, masks and volumes. Because a complete reading needs at least three studies of one patient, the set consists of patients followed for a disease. Each complete reading is one long task. On average it spans 4.7 studies and is scored on 17 structured answers and 14 report facts, so the 35 readings carry 606 answers and 501 facts over 166 studies.

\paragraph{Composition of the set.}
\Cref{tab:longset} lists the counts per disease for the 35 patients and 166 MRI studies of the complete-reading set. Each patient has 3 to 14 studies with a median of 4, and the set spans eight diseases. Glioma is the largest group, with 13 patients and 56 studies. The reference facts come from the radiology reports where a patient has them and from the segmentation masks of every study otherwise (the mask timeline).

\tabinput[t]{sec/tab_long_set}

{\let\scriptsize\footnotesize\tabinput[t]{sec/tab_long_ci_rows}}

\subsection{Intervals and paired differences}
\label{sec:app-source}

\paragraph{Intervals.}
All intervals of the complete readings are 95\% percentile intervals from 10{,}000 resamples of the 35 patients with a fixed seed. Patients are resampled as units as in \cref{sec:app-ci}. For Qwen3.5-397B, estimates from each of the three runs are computed on the same resampled patients and averaged across the three. The point estimates equal those of \cref{tab:longmodels}. \Cref{tab:longcirows} gives the intervals for every row, and \cref{tab:longci} gives the paired differences between settings.

\begin{table}[t]
\centering
\scriptsize
\setlength{\tabcolsep}{2.5pt}
\caption{Paired differences between settings on the 35 patients, in percentage points, with 95\% intervals from 10{,}000 resamples of patients.}
\label{tab:longci}
\begin{tabular}{@{}l ccc@{}}
\toprule
 & First reading & Critical facts & Report pass \\
\midrule
\multicolumn{4}{@{}l}{\emph{\harness $-$ fixed slices}} \\
\qwenicon Qwen3.5-397B & 24.3 [13.3, 33.7] & 10.7 [4.5, 17.4] & 15.2 [$-$2.9, 34.3] \\
\deepseekicon DeepSeek V4.1 Flash & 25.7 [16.2, 33.7] & 8.9 [2.8, 15.4] & 20.0 [5.7, 34.3] \\
\openaiicon GPT-6.1 Sol & 24.3 [10.9, 35.5] & 9.0 [2.4, 16.1] & 20.0 [2.9, 37.1] \\
\anthropicicon Claude Opus 5.5 & 20.9 [12.0, 28.7] & 11.8 [6.5, 17.6] & 28.6 [14.3, 42.9] \\
\geminiicon Gemini 3.8 Flash & 26.0 [14.8, 35.8] & 14.4 [7.6, 21.6] & 25.7 [8.6, 42.9] \\
\multicolumn{4}{@{}l}{\emph{Base agent $-$ fixed slices}} \\
\qwenicon Qwen3.5-397B & 0.3 [$-$4.7, 4.8] & $-$2.2 [$-$8.8, 3.9] & $-$7.6 [$-$21.0, 5.7] \\
\deepseekicon DeepSeek V4.1 Flash & $-$0.3 [$-$5.8, 4.9] & $-$0.4 [$-$6.6, 5.9] & $-$5.7 [$-$17.1, 5.7] \\
\openaiicon GPT-6.1 Sol & 13.0 [2.0, 25.2] & 4.5 [$-$3.2, 12.5] & 11.4 [$-$8.6, 31.4] \\
\anthropicicon Claude Opus 5.5 & 0.3 [$-$6.7, 7.8] & 6.6 [0.7, 12.6] & 11.4 [$-$2.9, 25.7] \\
\geminiicon Gemini 3.8 Flash & $-$1.4 [$-$9.3, 8.0] & 0.6 [$-$6.0, 7.4] & 2.9 [$-$14.3, 20.0] \\
\multicolumn{4}{@{}l}{\emph{\harness $-$ base agent}} \\
\qwenicon Qwen3.5-397B & 24.0 [14.2, 32.8] & 13.0 [6.7, 19.4] & 22.9 [5.7, 40.0] \\
\deepseekicon DeepSeek V4.1 Flash & 26.0 [15.6, 35.0] & 9.3 [3.2, 15.4] & 25.7 [8.6, 42.9] \\
\openaiicon GPT-6.1 Sol & 11.3 [$-$0.8, 21.8] & 4.5 [0.6, 9.0] & 8.6 [$-$2.9, 20.0] \\
\anthropicicon Claude Opus 5.5 & 20.5 [11.7, 28.9] & 5.2 [0.6, 10.2] & 17.1 [2.9, 31.4] \\
\geminiicon Gemini 3.8 Flash & 27.4 [15.8, 37.4] & 13.8 [6.7, 21.4] & 22.9 [5.7, 40.0] \\
\bottomrule
\end{tabular}
\end{table}

\subsection{Report scoring by three judges}
\label{sec:app-judges}

\begin{figure}[t]
\centering
\includegraphics[width=\columnwidth]{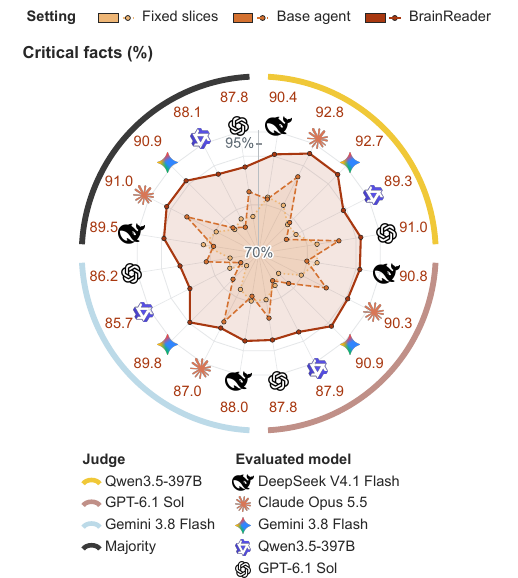}
\caption{\textbf{Critical facts stated correctly under each judge and under their majority.} Drawn as \cref{fig:results}(b), with the radial axis running from 70\% to 95\%.}
\label{fig:judgescritical}
\end{figure}

\paragraph{Three judges and their majority.}
All 735 reports behind \cref{tab:longmodels} (21 runs of 35 patients) were scored again by GPT-6.1 Sol and Gemini 3.8 Flash as judges. Both judges used the prompt, the parsing and the scoring function of the Qwen3.5-397B judge (\cref{tab:judges,fig:judgescritical}). Gemini 3.8 Flash returned a usable answer for 730 of the 735 reports. A majority score was defined before the scoring. A fact counts as stated correctly when at least two judges label it so, as contradicted when at least two label it so, and as not stated otherwise. A severe error counts when at least two judges record the same error on the same fact. For the five reports with two judges, both must agree.

\begin{table}[t]
\centering
\scriptsize
\setlength{\tabcolsep}{3.2pt}
\caption{Report scores of the complete readings under three judges and their majority (\%). \emph{Crit.} is the share of critical facts stated correctly, averaged over reports, and \emph{Pass} the share of reports that pass. Qwen3.5-397B rows are the mean of three runs. The Gemini 3.8 Flash judge covers 730 of the 735 reports.}
\label{tab:judges}
\begin{tabular}{@{}l cc cc cc cc@{}}
\toprule
 & \multicolumn{2}{c}{Qwen3.5-397B} & \multicolumn{2}{c}{GPT-6.1 Sol} & \multicolumn{2}{c}{Gemini 3.8 Flash} & \multicolumn{2}{c}{Majority} \\
\cmidrule(lr){2-3}\cmidrule(lr){4-5}\cmidrule(lr){6-7}\cmidrule(lr){8-9}
 & Crit. & Pass & Crit. & Pass & Crit. & Pass & Crit. & Pass \\
\midrule
\multicolumn{9}{@{}l}{\qwenicon\emph{Qwen3.5-397B}} \\
Fixed slices & 78.5 & 42.9 & 77.3 & 38.1 & 76.6 & 38.1 & 77.9 & 40.0 \\
Base agent & 76.3 & 35.2 & 76.2 & 29.5 & 74.1 & 29.9 & 76.0 & 29.5 \\
\harness & 89.3 & 58.1 & 87.9 & 53.3 & 85.7 & 49.0 & 88.1 & 54.3 \\
\multicolumn{9}{@{}l}{\deepseekicon\emph{DeepSeek V4.1 Flash}} \\
Fixed slices & 81.6 & 48.6 & 82.0 & 45.7 & 79.8 & 42.4 & 81.4 & 45.7 \\
Base agent & 81.2 & 42.9 & 79.9 & 40.0 & 78.8 & 40.0 & 79.3 & 40.0 \\
\harness & 90.4 & 68.6 & 90.8 & 65.7 & 88.0 & 57.1 & 89.5 & 65.7 \\
\multicolumn{9}{@{}l}{\openaiicon\emph{GPT-6.1 Sol}} \\
Fixed slices & 82.0 & 45.7 & 79.5 & 31.4 & 75.9 & 25.7 & 77.6 & 31.4 \\
Base agent & 86.5 & 57.1 & 83.3 & 45.7 & 80.8 & 44.1 & 82.7 & 45.7 \\
\harness & 91.0 & 65.7 & 87.8 & 54.3 & 86.2 & 51.4 & 87.8 & 54.3 \\
\multicolumn{9}{@{}l}{\anthropicicon\emph{Claude Opus 5.5}} \\
Fixed slices & 81.0 & 45.7 & 79.7 & 42.9 & 78.2 & 42.9 & 79.7 & 42.9 \\
Base agent & 87.5 & 57.1 & 85.4 & 45.7 & 85.6 & 51.4 & 86.4 & 51.4 \\
\harness & 92.8 & 74.3 & 90.3 & 65.7 & 87.0 & 57.1 & 91.0 & 65.7 \\
\multicolumn{9}{@{}l}{\geminiicon\emph{Gemini 3.8 Flash}} \\
Fixed slices & 78.3 & 40.0 & 75.7 & 34.3 & 73.5 & 28.6 & 76.9 & 37.1 \\
Base agent & 78.9 & 42.9 & 78.6 & 37.1 & 77.4 & 37.1 & 77.4 & 37.1 \\
\harness & 92.7 & 65.7 & 90.9 & 62.9 & 89.8 & 62.9 & 90.9 & 62.9 \\
\bottomrule
\end{tabular}
\end{table}

\paragraph{Agreement.}
The three judges gave the same label on 92.4\% of the critical facts (Fleiss $\kappa=0.83$) and on 82.2\% of all facts ($\kappa=0.79$). On the critical facts, Cohen's $\kappa$ between pairs of judges was 0.81 for Qwen3.5-397B and GPT-6.1 Sol, 0.79 for Qwen3.5-397B and Gemini 3.8 Flash, and 0.89 for GPT-6.1 Sol and Gemini 3.8 Flash.

\paragraph{Differences between settings.}
For all five models, critical-fact and pass scores were higher with \harness than as a base agent or on fixed slices. This held under each of the three judges and under their majority. Under the majority, with intervals computed as above, the 95\% interval of the paired difference excluded zero for 9 of the 10 critical-fact differences and for 7 of the 10 pass differences.

\subsection{Expert check of answers and reports}
\label{sec:app-human}

\paragraph{Setting.}
Two clinical experts in radiation oncology, certified by the American Board of Radiology, independently rated model outputs from the 20 public-dataset patients. They reviewed the outputs on an offline page that showed no model, setting or automatic score. The answer check had 60 structured answers, 15 from each of four models (Qwen3.5-397B, GPT-6.1 Sol, Claude Opus 5.5 and Gemini 3.8 Flash) and 20 from each setting. The benchmark scored 30 of them correct and 30 wrong. The questions asked about the side of the lesion (11), enhancement (25) and change between two studies (24). Each answer was shown with its question, the options and one axial slice per study at the level of the lesion. The rater marked it correct, wrong or cannot tell. The report check had 20 reports, one per patient and five per model (6 on fixed slices, 7 as a base agent and 7 with \harness). The reports were drawn across low, middle and high judge scores. For each report, the rater saw one slice per study and the impression, and could open the full text. The rater gave a score from 1 to 5 and marked whether a serious error was present. A medical imaging AI researcher rated the same items as a non-clinical reference.

\begin{figure*}[t]
\centering
\includegraphics[width=\textwidth]{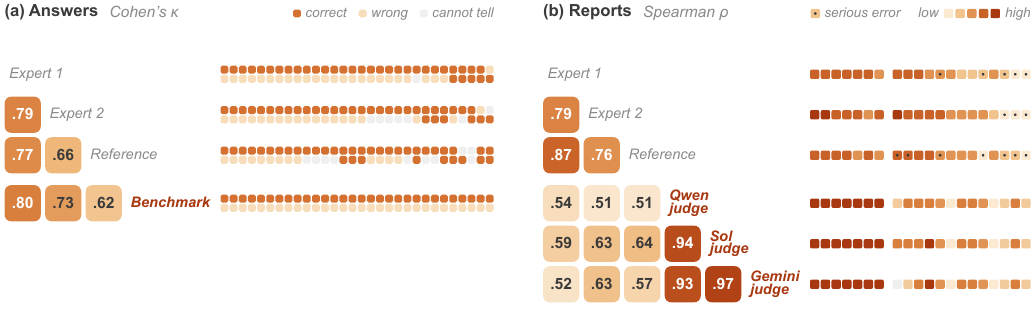}
\caption{\textbf{Expert check on the 20 public-dataset patients.} The triangles give the agreement of every pair, and each row on the right shows what that rater or scorer gave. (a) Cohen's $\kappa$ on 60 structured answers. For every rater the upper row of tiles holds the 30 answers the benchmark scored correct and the lower row the 30 it scored wrong, in the same column order. (b) Spearman $\rho$ on 20 reports, where a rater is represented by the 1 to 5 score and a judge by its share of critical facts stated (50\% to 100\%). The seven reports on the left passed under the Qwen3.5-397B judge. Dots mark serious errors flagged by a rater, and gray tiles mark reports without a score from the corresponding judge. \emph{Reference} is the non-clinical rater.}
\label{fig:human}
\end{figure*}

\paragraph{Answers.}
Both experts gave a verdict on 52 of the 60 answers and agreed on 47 of them (90.4\%, Cohen's $\kappa=0.79$, 95\% interval 0.59 to 0.96; \cref{fig:human}a). On these 47 answers, benchmark scoring matched the experts on 44 (93.6\%). Taken one at a time, the experts matched benchmark scoring on 53 of 59 and 46 of 53 answers ($\kappa=0.80$ and $0.73$).

\paragraph{Reports.}
The scores of the two experts agreed with an intraclass correlation ICC(2,1) of 0.78 (95\% interval 0.55 to 0.88) and a quadratic weighted $\kappa$ of 0.77. No two of their scores for one report differed by more than one point. With the reference rater included, ICC(2,1) was also 0.78. The scores of the three raters correlated with each other at Spearman $\rho=0.76$ to $0.87$ ($0.79$ between the two experts; \cref{fig:human}b). The 7 reports that passed had a mean expert score of 4.0, and no rater marked a serious error in any of them. The 13 that did not pass had a mean score of 2.8, and every serious-error mark fell in this group. By setting, the mean expert score was 3.9 with \harness (7 reports), 3.2 on fixed slices (6 reports) and 2.5 as a base agent (7 reports). Intervals are percentile intervals from 10{,}000 resamples of the items.

\subsection{Accuracy by level and patients with every answer correct}
\label{sec:app-attrition}

\begin{table*}[t]
\centering
\footnotesize
\setlength{\tabcolsep}{4pt}
\caption{Complete readings of 20 of the 35 patients with part of the images withheld, Qwen3.5-397B on fixed slices, accuracy (\%), mean of three runs. \emph{All studies, all series} is the fixed-slice setting with nothing withheld. \emph{Crit.} and \emph{Pass} score the report.}
\label{tab:evidence}
\begin{tabular}{@{}l ccccc ccccc@{}}
\toprule
 & First reading & General questions & Dis.-spec. & Crit. & Pass & L1 & L2 & L3 & L4 & L5 \\
\midrule
All studies, all series & 45.4 & 56.4 & 34.1 & 79.6 & 40.0 & 94.2 & 40.9 & 51.2 & 28.6 & 81.7 \\
Latest study only & 29.4 & 46.5 & 25.8 & 66.7 & 13.3 & 86.7 & 27.8 & 32.1 & 23.0 & 68.3 \\
T2 only & 34.9 & 50.6 & 32.6 & 70.8 & 30.0 & 90.8 & 27.9 & 54.8 & 29.4 & 63.3 \\
\bottomrule
\end{tabular}
\end{table*}

\begin{table*}[t]
\centering
\footnotesize
\setlength{\tabcolsep}{4.5pt}
\renewcommand{\arraystretch}{1.05}
\caption{Fixed-slice readings by further open-weight models. Complete readings of 35 test patients, accuracy (\%). \emph{First reading}, \emph{General questions} and \emph{Disease-specific} are the three stages of a reading. \emph{Critical facts} and \emph{Pass} score the free-text report. L1--L5 group the same structured answers by level; 15 of the readings have no L4 answer. A reading that ends without a submission counts as wrong throughout. The bottom row is the number of answers, critical facts or reports. Bold: best in each column.}
\label{tab:longold}
\begin{tabular}{@{}l ccc cc ccccc@{}}
\toprule
 & \multicolumn{3}{c}{Stage} & \multicolumn{2}{c}{Report} & \multicolumn{5}{c}{Structured answers by level} \\
\cmidrule(lr){2-4}\cmidrule(lr){5-6}\cmidrule(lr){7-11}
Model & First reading & General questions & Disease-specific & Critical facts & Pass & L1 & L2 & L3 & L4 & L5 \\
\midrule
\multicolumn{11}{@{}l}{\emph{Fixed slices, open-weight general VLMs}} \\
\gemmaicon Gemma 4 31B & \textbf{54.5} & 64.8 & \textbf{70.0} & 75.6 & 40.0 & 93.8 & \textbf{46.7} & 64.9 & \textbf{45.2} & 86.4 \\
\qwenicon Qwen3.8-27B & 48.6 & 62.7 & 58.6 & 82.4 & 40.0 & 90.1 & 39.3 & \textbf{65.6} & 38.1 & 77.3 \\
\glmicon GLM-4.6V~\cite{hong2025glm45v} & 49.0 & 54.9 & 54.3 & 71.6 & 25.7 & 86.4 & 41.1 & 59.1 & 21.4 & 63.6 \\
\qwenicon Qwen3-VL-32B~\cite{bai2025qwen3vl} & 24.0 & 63.1 & 58.6 & 79.0 & 31.4 & \textbf{97.5} & 21.4 & 48.7 & 23.8 & \textbf{90.9} \\
\qwenicon Qwen3-VL-30B-A3B & 19.9 & 52.5 & 45.7 & 65.9 & 17.1 & 88.9 & 19.3 & 35.7 & 21.4 & 61.4 \\
\qwenicon Qwen2.5-VL-32B & 12.7 & 40.2 & 32.9 & 54.8 & 17.1 & 70.4 & 10.5 & 27.9 & 16.7 & 47.7 \\
\qwenicon Qwen3-VL-8B & 18.5 & 54.1 & 60.0 & 67.3 & 14.3 & 87.7 & 20.0 & 39.0 & 16.7 & 75.0 \\
\multicolumn{11}{@{}l}{\emph{Fixed slices, open-weight medical VLM}} \\
\huatuoicon HuatuoGPT-3-27B & 53.1 & \textbf{65.2} & 61.4 & \textbf{83.7} & \textbf{51.4} & 95.1 & 43.9 & 63.6 & 40.5 & \textbf{90.9} \\
\midrule
{\color{black!60}$n$} & {\color{black!60}292} & {\color{black!60}244} & {\color{black!60}70} & {\color{black!60}175} & {\color{black!60}35} & {\color{black!60}81} & {\color{black!60}285} & {\color{black!60}154} & {\color{black!60}42} & {\color{black!60}44} \\
\bottomrule
\end{tabular}
\end{table*}

\paragraph{By level and by patient.}
In \cref{fig:results}(a), mean accuracy over the five models on fixed slices was 94.4\% at L1, 48.5\% at L2 and 46.7\% at L4. With \harness these values were 98.9\%, 73.4\% and 67.1\%, and each of the five models was higher at L2 and at L4 than on fixed slices. \Cref{fig:patients} counts the patients whose scored answers were all correct at every level up to the one shown. The last step also requires the report to pass. Seven of the 35 patients have no scored answers at L2, and 15 have none at L4. On fixed slices the share was 87.6\% at L1, 29.5\% after L2 and 15.2\% at the last step. With \harness it was 97.5\%, 37.5\% and 20.8\%. The 28 patients with L2 items averaged about ten each (285 in total), and most no longer had every answer correct after L2. Across 297 pooled interval-change judgments, Qwen3.5-397B answered 156 correctly on fixed slices, 173 as a base agent and 227 with \harness.

\subsection{Withholding earlier studies or series}
\label{sec:app-evidence}

\tabinput[t]{sec/tab_long_glimmer}
\begin{table*}[t]
\centering
\footnotesize
\setlength{\tabcolsep}{4pt}
\caption{\harness in the complete readings: its 18 tools, 15 medical tools in four groups and three that run the reading. Of these, the base agent has only the two that read an earlier report and submit a stage.}
\label{tab:harnesstools}
\begin{tabular}{@{}lll@{}}
\toprule
Group & Name & What it does \\
\midrule
Viewing & \texttt{overview} & evenly spaced axial levels of the whole brain, with the series side by side \\
 & \texttt{view} & one slice, or up to six crops with a chosen plane, center, size and window \\
 & \texttt{render} & one slice saved in reading orientation \\
 & \texttt{goto} & jump to a named anatomical position, shown in three planes for every series \\
 & \texttt{projection} & maximum or minimum intensity projection over a range of slices \\
 & \texttt{revisit} & list of the images made so far, to look at one again \\
\midrule
Reading values & \texttt{inspect} & shape, spacing and orientation of a series \\
 & \texttt{read\_intensity} & intensity statistics of a region and of its mirrored region \\
\midrule
Alignment & \texttt{check\_alignment} & whether each earlier study lines up with the current one \\
 & \texttt{align} & rigid registration of an earlier study onto the grid of another study \\
\midrule
Lesions & \texttt{segment} & lesion segmentation by a model chosen from the working diagnosis (\cref{tab:segmodels}) \\
 & \texttt{find\_lesions} & the regions that stand out most in one series \\
 & \texttt{lesion\_volume} & volume and largest axial diameter of one lesion from a seed point \\
 & \texttt{track\_lesion} & the same lesion measured in every study of the patient \\
 & \texttt{measure} & volume, components and extent of a mask drawn by the agent \\
\midrule
Reading & \texttt{request\_exam} & ask for further series of a study \\
 & \texttt{read\_prior\_report} & read the radiology report of an earlier study \\
 & \texttt{submit\_stage} & submit the current stage and receive the next one \\
\bottomrule
\end{tabular}
\end{table*}

\paragraph{Setting.}
To see which images the fixed-slice scores rest on, we ran Qwen3.5-397B again on 20 of the 35 patients on fixed slices with part of the images withheld (\cref{tab:evidence}). The task text and the scoring were unchanged, and each condition was run three times. One condition gave the latest study alone with all its series, and the other gave every study with the T2 series alone.

\paragraph{Results.}
The first reading was 45.4\% with all images, 29.4\% with the latest study alone and 34.9\% with T2 alone. With the latest study alone, the paired differences from all images were $-16.0$ points [$-21.1$, $-10.7$] on the first reading and $-9.9$ [$-15.7$, $-4.4$] on the general questions. The differences were $-12.9$ [$-20.7$, $-5.4$] on critical facts and $-26.7$ [$-40.0$, $-13.3$] on the pass rate. By level they were $-7.5$ [$-15.0$, $-1.7$] at L1, $-13.1$ [$-18.8$, $-7.1$] at L2 and $-19.0$ [$-32.6$, $-6.7$] at L3. With T2 alone, the differences were $-10.5$ points [$-15.1$, $-6.0$] on the first reading, $-5.8$ [$-11.1$, $-0.8$] on the general questions, $-13.0$ [$-18.5$, $-7.4$] at L2 and $-18.3$ [$-33.3$, $-6.7$] at L5. With the latest study alone, the model still stated a direction (increased, decreased or stable) in 150 of the 231 answers about change over the three runs. Intervals are computed as in \cref{sec:app-source}, with the 20 patients resampled.

\subsection{Further models}
\label{sec:app-models}

\begin{table*}[t]
\centering
\footnotesize
\setlength{\tabcolsep}{3pt}
\caption{Segmentation models behind the segmentation tool of \harness. The tool takes the first model listed for the agent's working diagnosis whose input series are all present in the study. T1c is the post-contrast T1.}
\label{tab:segmodels}
\begin{tabular}{@{}llll@{}}
\toprule
Model & Working diagnosis & Input series & Volumes returned \\
\midrule
MIST~\cite{celaya2024mist} & Glioma & T1, T1c, T2, FLAIR & enhancing, core, FLAIR abnormality \\
GlioMODA~\cite{canisius2026gliomoda} & Glioma, no T1c & T1, T2, FLAIR & total lesion \\
Blackbean~\cite{huang2024stunet} & Metastasis & T1, T1c, T2, FLAIR & enhancing, core, FLAIR abnormality \\
AURORA~\cite{buchner2023aurora,buchner2023core} & Metastasis, no T1c & FLAIR & total lesion \\
VS nnU-Net, T1c~\cite{kujawa2024vs} & Vestibular schwannoma & T1c & tumor \\
VS nnU-Net, T2~\cite{kujawa2024vs} & Vestibular schwannoma, no T1c & T2 & tumor \\
LST-AI~\cite{wiltgen2024lstai} & Demyelination, small vessel disease & T1, FLAIR & white matter lesions \\
\bottomrule
\end{tabular}
\end{table*}

Eight further open-weight models read the 35 patients on fixed slices (\cref{tab:longold}).

Muse Glimmer 30B read the 35 patients once in each of the three settings, at its default reasoning strength (high) and with at most 6{,}000 output tokens (\cref{tab:longglimmer}). First-reading accuracy was 46.2\% [35.5, 58.0] on fixed slices, 45.5\% [37.5, 54.1] as a base agent and 65.1\% [50.4, 76.4] with \harness. The paired difference of \harness over fixed slices was 26.3 points [10.8, 40.6] at L2. With \harness, the opening prompt of three readings exceeded the 131{,}072-token context of the model. These readings made no submission and count as wrong throughout (\cref{app:sec:scoring}). The lower block of the table gives the other 32 patients.

\section{Harness and reading guide}
\label{sec:app-harness}

\paragraph{\harness in the complete readings.}
\harness is what the agent is given beyond the 3D volumes, the shell, Python and the image viewer of the base agent. It has 18 tools and a reading guide. Fifteen medical tools view a volume, read values from it, align the studies of different visits, and segment, measure and track lesions (\cref{tab:harnesstools}). The other three tools ask for further series of a study, read the radiology report of an earlier study, and submit a stage. The reading guide is one page of 25 reading skills, distilled from clinical reading guidance such as the RANO criteria for response assessment~\cite{wen2010rano,wen2023rano2}. It has four parts: the working method, the reading rules, how to measure, and how to decide change. Its rule for change calls a volume increased or decreased when it differs from the previous study by more than 20\% and by more than 1\,mL, and stable otherwise. The task text of 17 of the 35 complete readings, those from the public glioma, metastasis and demyelination datasets, states this same rule. The task text is identical in all three settings, so fixed slices, the base agent and \harness all receive the rule in these 17 readings. The three vestibular schwannoma readings specify at least a 40\% rise (increased) or 65\% fall (decreased), and the 15 routine population readings state no volume threshold. Any model that can call tools can be run with \harness.

\paragraph{Segmentation models.}
The segmentation tool returns lesion volumes, lesion counts and overlays from six pretrained segmentation models in seven configurations (\cref{tab:segmodels}). The agent passes its working diagnosis, and the tool takes the first model for that diagnosis whose input series are all present in the study. The reference diagnosis plays no part in this choice. For glioma and metastasis, the four-sequence models are used when the study names a post-contrast T1, as in the public tumor datasets. The models without contrast are used otherwise, as in MR-RATE. The models without contrast return one total lesion volume. Meningioma, infarct and lymphoma have no model, and the tool then tells the agent to judge the study from the images.

\section{Scope and limits}
\label{sec:app-limits}

\paragraph{References.}
The reference for a routine study is the radiologist's report, and the reference facts cover what the report documents. A finding stated by the model and omitted by the reference is therefore logged and not scored (\cref{app:sec:scoring}). When the radiologist's report says ``normal'', that statement is taken as the reference answer.

\paragraph{Input and population.}
Fixed slices show up to sixteen atlas-space levels about 7.7\,mm apart, so a lesion thinner than that can fall between levels. We keep these items, so single-step scores reflect this limit of fixed-slice input. The complete readings compare fixed slices with 3D volume access on the same 35 patients. The atlas registration is rigid. The agent starts from T1, T2, FLAIR and, where the dataset labels it, the post-contrast T1. Reasons for the examination are provided verbatim because a reader has them.

\paragraph{\harness.}
The segmentation tool covers the diagnoses of \cref{tab:segmodels}, and meningioma, infarct and lymphoma are read from the images alone. A reading has a budget of 600 seconds.

\paragraph{Scope of the 35 readings.}
Five models ran in all three settings on these 35 patients, and the released \harness lets others extend both the model list and the patient set.

\paragraph{Release.}
We release the task cards, \harness with its tools and reading guide, the scoring code, and the public-dataset questions with their references.
Because MR-RATE is a credentialed dataset, its questions are released as study identifiers, card identifiers and rendering rules.
Its images, reports and references remain under the MR-RATE access agreement so that authorized users can regenerate every item exactly.
Example-split studies shown in this paper come from the public datasets only. \Cref{fig:reading} shows one of the 35 scored test readings, and \cref{sec:app-example} gives the task of another.

\section{Example of a complete reading}
\label{sec:app-example}

This section reproduces one of the 35 complete readings as the model receives it, for a metastasis patient with four studies from a public dataset. The general questions appear after the report is submitted, and the disease-specific questions after them. The report is scored against 24 reference facts, of which the five marked with an asterisk are critical.

\begin{promptbox}[Task text\ptag{shown at the start}]
This is a new brain MRI examination. The patient is a 31-year-old female. Clinical information: No clinical information was given.

Imaging available: 4 examinations of this patient, listed in time order, Study 1 to Study 4. Study 4 is the current examination. Each has T1-weighted, contrast-enhanced T1-weighted, T2-weighted and FLAIR series. No radiology reports are available for the earlier studies. Which series, slices and tools you use is up to you.

The studies are in time order. Study 2 is about 0.1 years after Study 1. Study 3 is about 0.1 years after Study 2. Study 4 is about 0.2 years after Study 3.

Study 1 is in \pmono{/data/study-1/}: \pmono{flair, t1c, t1w, t2w}.\\
Study 2 is in \pmono{/data/study-2/}: \pmono{flair, t1c, t1w, t2w}.\\
Study 3 is in \pmono{/data/study-3/}: \pmono{flair, t1c, t1w, t2w}.\\
Study 4 is in \pmono{/data/study-4/}: \pmono{flair, t1c, t1w, t2w}.

In each study the series are co-registered, at 1 mm, with image left the patient's right on axial and coronal views. t1c is the contrast-enhanced T1. These images are not in MNI space, so navigation by anatomical landmark is not reliable; use view and overview.

No radiology reports exist for these studies.

You have 600 seconds for the whole task. The task has stages, and each stage's questions appear only after you submit the stage before it with \pmono{submit\_stage}.

Stage A, now: Write a brain MRI report from the supplied studies. Describe the intracranial findings, compare with any prior study that has been supplied, and give a working diagnosis and an impression. No questions are given yet. Use the reading tools; write code only when no tool does what you need. Submit with \pmono{submit\_stage(stage=\pmono{"A"}, findings=..., report=...)}:

findings: a JSON object

\begin{promptcode}

\pcla{\{}

\pclb{"technique": \{"series\_seen": [series names], "contrast\_given": "yes" | "no" | "cannot determine", "contrast\_basis": "what you compared to decide, required when there are two or more T1 series"\},}

\pclb{"survey": \{"left\_right\_compared": true | false, "checked\_regions": [regions you checked, including skull\_base, sella and posterior\_fossa when you list no lesions]\},}

\pclb{"global": \{"normal": true | false, "ventricles": "normal" | "enlarged", "atrophy": "none" | "age-appropriate" | "more than expected", "white\_matter": "none" | "few foci" | "confluent"\},}

\pclb{"lesions": [\{"id": "L1", "rank": 1, "mni": [x, y, z], "series": "flair", "index": 92, "seen\_on": [at least two series], "evidence": [image ids such as "v12"], "size\_mm": 18, "signal": \{"t1w": "...", "t2w": "...", "flair": "..."\}, "enhancement": "ring" | "solid" | "none" | "not assessed", "change\_vs\_prior": "new" | "larger" | "stable" | "smaller" | "resolved" | "no prior", "reasoning": "from features to diagnosis"\}],}

\pclb{"diagnosis": \{"working": "most likely diagnosis, or none stated", "differentials": []\},}

\pclb{"recommendation": []}

\pcla{\}}

\end{promptcode}

Describe the findings on Study 4, the current examination. mni is the image world coordinate in millimetres. rank 1 is the most important finding. evidence lists the ids of images in which you saw the lesion.

Include in findings.json a \pmono{"timeline"} array with one entry per study:

\begin{promptcode}

\pclb{\{"study": n, "enhancing\_tumour\_present": "yes|no", "enhancing\_volume\_ml": number, "flair\_abnormality\_ml": number, "change\_vs\_previous": "increased|decreased|stable|no prior"\}.}

\end{promptcode}

A volume counts as increased or decreased when it differs from the previous study by more than 20\% of the previous volume and by more than 1 mL; otherwise it is stable.

report: text with three sections, Findings, Comparison and Impression, written as a radiology report.

Submit stage A within about two thirds of your time, so that the questions that follow can be answered.
\end{promptbox}

\begin{promptbox}[General questions\ptag{shown after the first submission}]
\pq{1}{Leaving aside anything outside the skull, does this exam show any intracranial finding? Anatomic variants and postoperative change count as findings.}{yes \textbar\ no \textbar\ cannot determine}
\pq{2}{Which category best describes the main intracranial finding on this exam, if there is one?}{no intracranial abnormality \textbar\ white matter foci only \textbar\ volume loss with or without white matter foci \textbar\ mass or tumour \textbar\ infarct \textbar\ bleeding \textbar\ demyelinating plaques \textbar\ vascular lesion \textbar\ cyst or anatomic variant \textbar\ postoperative change \textbar\ cannot determine}
\pq{3}{On which side of the patient is the largest focal finding located?}{left \textbar\ right \textbar\ both sides \textbar\ cannot determine}
\pq{4}{For the main lesion, what is the most likely diagnosis, and which other diagnoses should still be considered?}{metastasis \textbar\ meningioma \textbar\ glioma \textbar\ schwannoma \textbar\ pituitary adenoma \textbar\ lymphoma \textbar\ arachnoid cyst \textbar\ other benign cyst \textbar\ pineal cyst \textbar\ mega cisterna magna \textbar\ Rathke or pars intermedia cyst \textbar\ empty sella \textbar\ chronic infarct or encephalomalacia \textbar\ acute or subacute infarct \textbar\ hemorrhage or hematoma \textbar\ nonhemorrhagic subdural collection \textbar\ developmental venous anomaly \textbar\ cavernoma \textbar\ aneurysm \textbar\ AVM or fistula \textbar\ demyelinating disease \textbar\ infection or abscess \textbar\ post-treatment change \textbar\ cortical dysplasia or heterotopia \textbar\ epidermoid cyst \textbar\ colloid cyst \textbar\ lipoma \textbar\ other \textbar\ cannot determine}
\pq{5}{What is the total volume of enhancing tumour on this study, in millilitres?}{a number in mL}
\pq{6}{What is the volume, in millilitres, of the peritumoral oedema or FLAIR signal abnormality?}{a number in mL}
\pq{7}{How has the enhancing tumour volume changed between study 3 and study 4?}{increased \textbar\ decreased \textbar\ unchanged \textbar\ cannot determine}
\pq{8}{Of the supplied studies, in which one is the tumour largest?}{Study 1 \textbar\ Study 2 \textbar\ Study 3 \textbar\ Study 4 \textbar\ cannot determine}
\pq{9}{Considering all supplied studies in time order, which best describes the course of the size of the main lesion?}{progressively larger \textbar\ progressively smaller \textbar\ stable throughout \textbar\ stable, then larger \textbar\ stable, then smaller \textbar\ smaller, then larger \textbar\ larger, then smaller \textbar\ smaller, then stable \textbar\ larger, then stable \textbar\ other pattern \textbar\ cannot determine}
\end{promptbox}

\begin{promptbox}[Disease-specific questions\ptag{shown after the general questions}]
The working diagnosis for this patient is metastasis.

\pq{10}{How many separate tumours are present in this study?}{one \textbar\ two to four \textbar\ five to ten \textbar\ more than ten \textbar\ cannot determine}
\pq{11}{Between which two consecutive studies did the enhancing tumour volume decrease the most?}{Study 1 to Study 2 \textbar\ Study 2 to Study 3 \textbar\ Study 3 to Study 4 \textbar\ cannot determine}
\pq{12}{Is there a necrotic component within the tumour?}{present \textbar\ absent \textbar\ cannot determine}
\end{promptbox}

\begin{promptbox}[Reference facts for the report\ptag{used for scoring}]
\pfact{\textbf{*}}{Study 4 (the current study) shows at least one intracranial finding, so it is not a normal study.}
\pfact{\textbf{*}}{The main intracranial finding on Study 4 (the current study) is best described as: mass or tumour.}
\pfact{\textbf{*}}{On Study 4 (the current study), the largest focal finding is on the left side of the patient.}
\pfact{\textbf{*}}{The working diagnosis for this patient is metastasis.}
\pfact{\textcolor{black!45}{--}}{On Study 4 (the current study), the total volume of enhancing tumour is 0.74 mL.}
\pfact{\textcolor{black!45}{--}}{On Study 4 (the current study), the volume of peritumoral oedema or FLAIR signal abnormality is 0.96 mL.}
\pfact{\textbf{*}}{Between Study 3 and Study 4, the enhancing tumour volume has remained stable (unchanged).}
\pfact{\textcolor{black!45}{--}}{Of the supplied studies, the tumour is largest on Study 1.}
\pfact{\textcolor{black!45}{--}}{Across all supplied studies in time order, the course of the size of the main lesion is: smaller, then stable.}
\pfact{\textcolor{black!45}{--}}{Study 4 (the current study) shows more than ten separate tumours.}
\pfact{\textcolor{black!45}{--}}{Of all consecutive pairs of studies, the enhancing tumour volume decreased the most from Study 1 to Study 2.}
\pfact{\textcolor{black!45}{--}}{On Study 4 (the current study), a necrotic component within the tumour is absent.}
\pfact{\textcolor{black!45}{--}}{On Study 1, enhancing tumour is present.}
\pfact{\textcolor{black!45}{--}}{On Study 1, the total volume of enhancing tumour is 14.35 mL.}
\pfact{\textcolor{black!45}{--}}{On Study 1, the volume of peritumoral oedema or FLAIR signal abnormality is 107.07 mL.}
\pfact{\textcolor{black!45}{--}}{On Study 2, enhancing tumour is present.}
\pfact{\textcolor{black!45}{--}}{On Study 2, the total volume of enhancing tumour is 3.18 mL.}
\pfact{\textcolor{black!45}{--}}{On Study 2, the volume of peritumoral oedema or FLAIR signal abnormality is 5.93 mL.}
\pfact{\textcolor{black!45}{--}}{Between Study 1 and Study 2, the enhancing tumour volume has decreased.}
\pfact{\textcolor{black!45}{--}}{On Study 3, enhancing tumour is present.}
\pfact{\textcolor{black!45}{--}}{On Study 3, the total volume of enhancing tumour is 0.96 mL.}
\pfact{\textcolor{black!45}{--}}{On Study 3, the volume of peritumoral oedema or FLAIR signal abnormality is 1.34 mL.}
\pfact{\textcolor{black!45}{--}}{Between Study 2 and Study 3, the enhancing tumour volume has decreased.}
\pfact{\textcolor{black!45}{--}}{On Study 4 (the current study), enhancing tumour is present.}
\end{promptbox}

\end{document}